\PassOptionsToPackage{table}{xcolor}
\documentclass[utf8]{FrontiersinHarvard}

\usepackage{url,hyperref,microtype,subcaption}
\usepackage[onehalfspacing]{setspace}

\usepackage{amsmath,amssymb,amsfonts}
\usepackage{graphicx}
\usepackage{textcomp}
\usepackage{tabularx}
\usepackage{multirow}
\usepackage{pifont}
\usepackage{caption}
\usepackage{xcolor}
\usepackage{booktabs}
\usepackage{longtable}

\def\keyFont{\fontsize{8}{11}\helveticabold }
\def\firstAuthorLast{Al Khansa {et~al.}}
\def\Authors{Hadi Al Khansa\,$^{1}$ Chaymaa Abbas\, $^{1}$ and Mariette Awad\,$^{1,*}$}
\def\Address{$^{1}$Department of Electrical and Computer Engineering, American University of Beirut, Beirut, Lebanon}
\def\corrAuthor{Mariette Awad}
\def\corrEmail{mariette.awad@aub.edu.lb}

\begin{document}
\onecolumn
\firstpage{1}

\title[LLM Evaluation as Infrastructure]{What Benchmarks Measure and What They Miss: LLM Evaluation as Technical and Governance Infrastructure}

\author[\firstAuthorLast ]{\Authors}
\address{}
\correspondance{}

\extraAuth{}

\maketitle

\begin{abstract}
\section{}
As Large Language Models (LLMs) become more capable and are increasingly used in practical applications, reliable evaluation becomes more important. Benchmarks are the main method used to compare models across commonsense reasoning, knowledge, mathematics, summarization, programming, and more recent reasoning tasks. However, the results presented by benchmarks are highly dependent on the benchmarks selected and on the way the evaluations are performed.

In this review, we first study how LLM benchmarks evolved from standard NLP tasks to more challenging reasoning and real-world problems. We show that newer benchmarks have increased the difficulty of evaluation, but problems such as saturation, data contamination, and sensitivity to evaluation settings are still present. We then examine six major leader-boards and show that they use different benchmark sets, few-shot settings, answer extraction methods, and scoring metrics. Therefore, the standardization provided by leader-boards remains limited. We also discuss important properties that are not captured well by capability scores alone, including reliability, factuality, safety, fairness, multilingual performance, calibration, agentic behavior, and deployment outcomes. Based on these observations, we present a three-layer framework for LLM evaluation infrastructure. The first layer concerns the governance and maintenance of benchmarks, the second concerns evaluation protocols, and the third concerns how evaluation results influence model development, selection, and deployment. Finally, we present recommendations for future evaluation ecosystems, including multidimensional reporting, transparent evaluation settings, and evaluations that better match the intended deployment conditions.

\tiny
 \keyFont{ \section{Keywords:} large language models, benchmarking, evaluation infrastructure, leaderboards, measurement validity, AI governance, deployment suitability, review}
\end{abstract}

\section{Introduction}
\label{sec:introduction}
As large language models (LLMs) continue to grow in size and capability, the need for robust and reliable methods for evaluating their performance has become increasingly evident. Over the past few years, numerous benchmarks have been proposed across a variety of Natural Language Processing (NLP) tasks, each offering distinct strengths and limitations. Widely used examples include the MMLU commonsense reasoning benchmark \citep{hendrycks2021measuring}, the CNN/DailyMail summarization benchmark \citep{cnn}, and the Natural Questions benchmark for knowledge retrieval \citep{kwiatkowski-etal-2019-natural}. While these benchmarks have supported significant progress, the absence of consistent evaluation standards has made it difficult to reproduce results and compare systems reliably, often leading to contradictory findings \citep{lee2023holistic}. Consequently, standardization is increasingly viewed as essential for assessing models on a level playing field and identifying their strengths and weaknesses.

In response, several efforts have attempted to provide unified frameworks for evaluating LLMs. Organizations such as Hugging Face \citep{open-llm-leaderboard}, Stanford University \citep{lee2023holistic}, OpenCompass \citep{compassrank-llm-leaderboard}, and BigCode \citep{bigcode-llm-leaderboard} have introduced leaderboard-based evaluation systems. However, these frameworks differ in benchmark selection, evaluation metrics, hyperparameter choices, and reporting conventions, reinforcing rather than resolving inconsistencies in how model performance is assessed.

Notably, some leaderboard maintainers—including Hugging Face—have expressed concerns about the long-term utility of public leaderboards and have discontinued them. According to their reports, many benchmarks are reaching saturation \citep{make-leaderboards-steep-again}, narrowing performance gaps to the point where score differences no longer meaningfully distinguish models. Competitive pressure has also contributed to benchmark contamination, both deliberate and accidental, where models gain an advantage from having encountered evaluation data during training \citep{sainz-etal-2023-nlp}. Furthermore, many benchmarks primarily measure narrow academic or test-like competencies rather than general reasoning, adaptability, or real-world utility \citep{huggingfaceOpenllmleaderboardopen_llm_leaderboardIts, fodor2025linegoesupinherent}. Recent work further suggests that some evaluations capture a model's ability to exploit test artifacts rather than reflect genuine generalization \citep{mcintosh2024inadequacieslargelanguagemodel}.

Additional limitations of leaderboard-based evaluation have also been documented, including an over-reliance on multiple-choice formats and sensitivity to choice ordering effects \citep{pezeshkpour2023largelanguagemodelssensitivity}, lack of standardized hyperparameters and evaluation metrics \citep{mcintosh2024inadequacieslargelanguagemodel}, and heavy dependence on benchmarks without sufficient human validation \citep{zhou2023instructionfollowingevaluationlargelanguage, wang2024mmluprorobustchallengingmultitask}.

These issues have become more pronounced with the emergence of reinforcement-learning-based reasoning models, which demonstrate significantly stronger problem-solving capabilities than earlier generations of LLMs. These models are trained to optimize both chain-of-thought accuracy and final outputs, often producing long sequences of intermediate reasoning tokens at inference time. Models such as OpenAI’s o-series have demonstrated the ability to solve graduate-level scientific problems, rendering many earlier benchmarks insufficient. As a result, new evaluation suites have emerged focused on advanced reasoning and programming challenges.

Although these reasoning-oriented benchmarks go beyond multiple-choice testing and include more complex tasks such as code generation \citep{jain2024livecodebench} and pull-request repair \citep{jimenez2024swebench}, they still share several of the structural challenges of earlier evaluation frameworks. For example, benchmarks such as HumanEval, Math500, and MMLU-Pro already show signs of saturation according to reporting from the Artificial Analysis leaderboard \citep{artificialanalysisIntelligenceBenchmarking}. In addition, some evaluation protocols rely heavily on LLMs themselves to score outputs, often with limited human involvement, raising concerns about the reliability and interpretability of reported results. Furthermore, several benchmarks—such as AIME 2024—are publicly available standardized tests, increasing the risk of memorization or overfitting. Finally, evaluation hyperparameters remain arbitrary or under-specified, including criteria such as repetition count, decoding strategies, or temperature settings \citep{artificialanalysisIntelligenceBenchmarking}. As a result, many of the challenges associated with evaluating earlier LLMs persist when assessing more advanced reasoning-focused systems.

Recent survey work has attempted to organize the LLM evaluation landscape according to capability, domain, and methodological properties \citep{an2025survey, zhang2024evaluation}. Other work, such as \textit{LongLeader}, focuses on making long-context evaluations more consistent across models \citep{guo2025longleader}. These efforts are useful, but they mostly focus on adding benchmarks, organizing existing benchmarks, or improving the evaluation tools used to run them.

In this work, we study benchmarking as a complete evaluation system rather than only as a collection of benchmarks. We argue that benchmarks also act as \textit{evaluation infrastructure}, because the benchmarks that are selected and the way they are evaluated determine which model capabilities become visible and which model comparisons are considered meaningful. We divide this infrastructure into three layers. The \textit{governance and stewardship layer} concerns which benchmarks are selected, who maintains them, and when they should be updated or retired. The \textit{protocol layer} concerns how a model is evaluated, including prompting, few-shot settings, decoding, answer extraction, and scoring. Finally, the \textit{interaction and consequence layer} concerns how benchmark results affect research priorities, model selection, and deployment decisions. Therefore, the main contribution of this review is not to propose another benchmark, but to connect the technical problems observed in current evaluations to the larger system in which benchmarks are selected and used.

The rest of the paper is organized as follows. Section~\ref{section:scope} describes the review scope and methodology. Section~\ref{section:common_benchmarks} studies the evolution of commonly used LLM benchmarks. Section~\ref{section:standardiation} examines the main leader-boards and the extent to which they standardize evaluation. Section~\ref{section:beyond} discusses important properties that capability scores do not measure well. Section~\ref{section:framework} presents the proposed three-layer framework, Section~\ref{section:principles} presents recommendations for future evaluation ecosystems, Section~\ref{section:limitations} discusses the limitations of this review and future research directions, and Section~\ref{section:conclusion} concludes the paper.

\section{Review Scope and Methodology}\label{section:scope}

\subsection{Scope and Review Questions}
This review focuses on three main questions. First, we study how LLM benchmarks evolved in terms of task coverage, construction method, and difficulty. Second, we examine whether leader-board based evaluations produce model comparisons that are consistent and reproducible. Third, we study what the observed evaluation practices imply for the way benchmarks should be selected, maintained, and interpreted. The review focuses on general-purpose text and code LLMs. Benchmarks that are limited to speech, vision-only models, robotics, recommender systems, or a single specialized application are outside the scope of this review.

\subsection{Source Identification and Selection Criteria}
The benchmarks reviewed in this paper were identified from three main sources. First, we considered benchmarks reported in widely cited model papers, including the LLaMA \citep{touvron2023llama}, Mixtral \citep{jiang2024mixtral}, and GPT-4 \citep{openai2023gpt4} papers. Second, we considered the benchmarks used by the leader-boards studied in Section~\ref{section:standardiation}. Third, we searched arXiv, the ACL Anthology, and Google Scholar using combinations of terms such as ``large language model'', ``benchmark'', ``evaluation'', ``leaderboard'', ``contamination'', and ``saturation'', and we also followed references from the papers found in this search. Monthly download counts were obtained from the Hugging Face Hub. The search covered work published from 2015, which is the year of the earliest benchmark included in this review, until April 2025, when the data collection was completed.

A benchmark was included if it evaluates general-purpose LLMs on text or code, is publicly documented in a paper or dataset card, and is reported by at least one of the leader-boards studied here or by one of the model papers listed above. We also focused on benchmarks that are well cited or heavily downloaded, as shown in Table~\ref{tab:benchmark_info}. Benchmarks were excluded if they were specific to another modality, limited to one vertical application, deprecated without a maintained version, or only reported by their own authors. Using these criteria, we selected the 28 benchmarks shown in Table~\ref{tab:benchmark_info}. It is important to note that this list is representative rather than exhaustive. The goal is to study common benchmark categories, curation methods, and recurring evaluation problems rather than to provide a list of every LLM benchmark in the literature.

\subsubsection{Data Collection}
To comprehensively analyze the current landscape of LLM evaluation, we selected leader-boards that assessed models from prominent providers, such as Meta's Llama series, Alibaba's Qwen, OpenAI's GPTs, Anthropic's Claude, Cohere's Command R series, and Mistral. This selection results in a comprehensive overview of the current open-source and proprietary model landscapes.
\subsubsection{Data Extraction Process}
Data extraction was performed through two primary methods:
\begin{enumerate}
\item \textbf{Manual extraction}: Model scores across benchmarks were manually collected from leader-board web interfaces. This was done for all leader-boards except the Huggingface Open LLM Leader-boards.
\item \textbf{API-based extraction}: As will be shown in following sections, the Huggingface Open LLM Leader-boards assess thousands of models. Getting the total count of models is cumbersome manually. Therefore, we accessed the JSON responses from APIs used by leader-board websites, and we programmatically extracted data.
\end{enumerate}
For each leader-board we identified, we extracted:
\begin{itemize}
\item Model names and versions from the table rows.
\item Scores across all evaluated benchmarks from the columns.
\end{itemize}
\subsubsection{Benchmark and Evaluation Methodology Documentation}
The specific benchmarks and evaluation methodologies employed by each leader-board were documented through multiple sources:
\begin{itemize}
\item \textbf{Direct column headers}: Some leaderboards, such as HELM (Holistic Evaluation of Language Models), embedded evaluation methodology information directly within their result table column headers, or had accompanying papers that explained the methods \citep{lee2023holistic}.
\item \textbf{Documentation pages}: Other leader-boards, such as the Hugging Face Open LLM Leader-board, documented their detailed evaluation methodology on dedicated ``About'' pages, which we reviewed.
\end{itemize}

\section{Evolution of LLM Evaluation: From Tasks to Reasoning and Real-World Performance}\label{section:common_benchmarks}
\begin{figure}[]
    \centering
    \includegraphics[width=\linewidth]{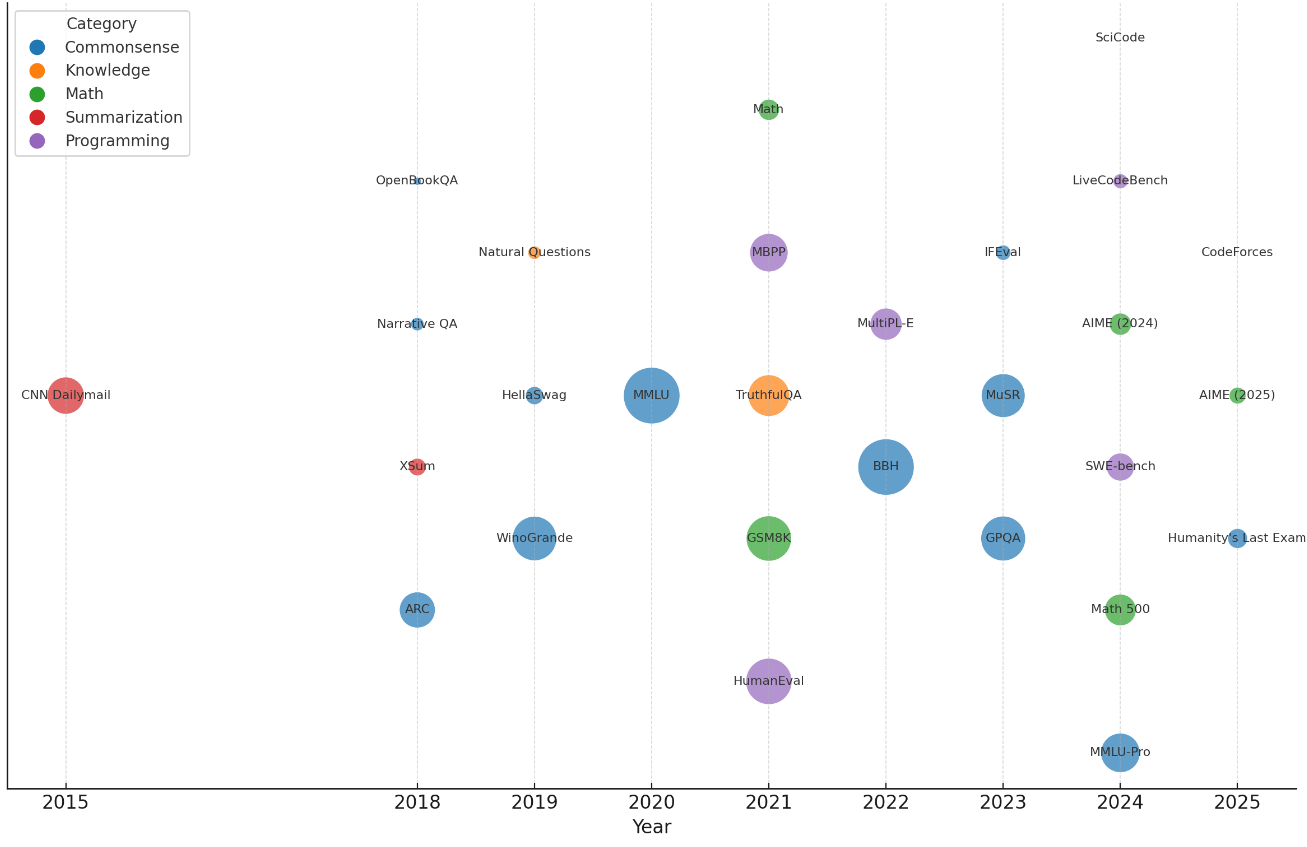}
    \caption{The timeline of the studied benchmarks. The size of the points represents the relative number of monthly downloads each benchmark receives}
    \label{fig:timeline}
\end{figure}

\begin{figure}[]
    \centering
    \includegraphics[width=\linewidth]{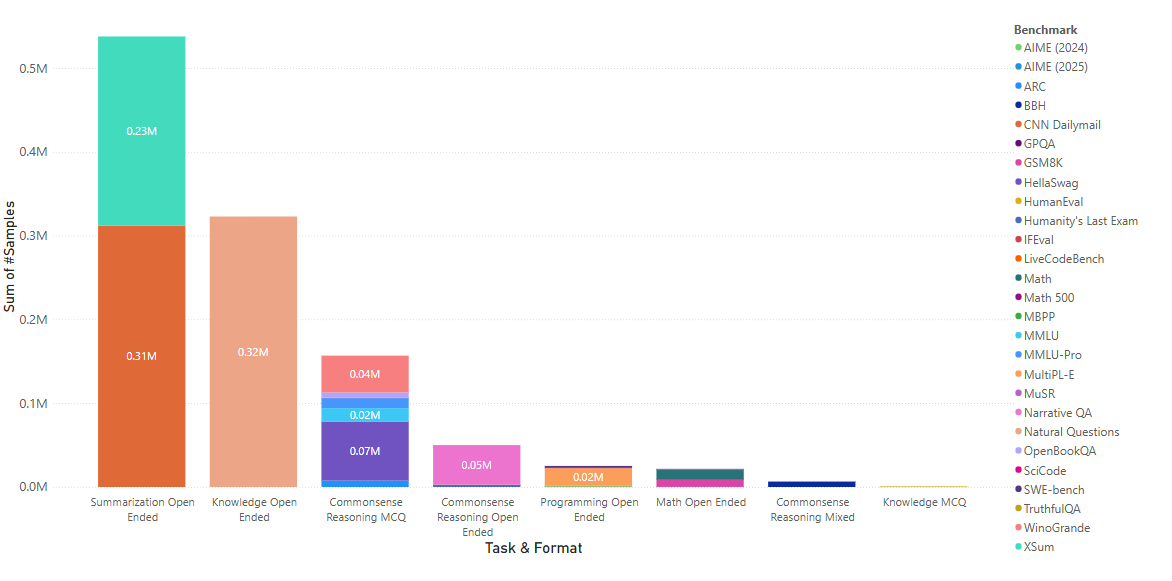}
    \caption{The sizes of common benchmarks sorted by task and format}
    \label{fig:1}
\end{figure}

This section reviews how commonly used LLM benchmarks evolved and what their construction and adoption tell us about current evaluation practices. Below is a categorized list of benchmarks commonly reported on in public leader-boards and popular LLM papers such as the LLAMA \citep{touvron2023llama}, Mixtral \citep{jiang2024mixtral}, and GPT-4 \citep{openai2023gpt4} papers. Table \ref{tab:benchmark_info} shows the citations, monthly downloads from Huggingface, years of publication, and curation methods for the presented benchmarks, while figure \ref{fig:timeline} presents a timeline of the benchmarks with their current relative monthly downloads. Moreover, figure \ref{fig:1} shows the sizes, targeted tasks, and formats of the benchmarks. We can see from Table \ref{tab:benchmark_info} that the benchmarks studied are well cited in the literature and/or are being heavily downloaded. Figure \ref{fig:timeline} shows a heavier focus on common sense benchmarks throughout the years as indicated by their  higher number of downloads relative to other categories, which signifies their popularity. Figure \ref{fig:1} shows that open ended summarization benchmarks are largest in size, but the MCQ commonsense reasoning category has the most benchmarks  produced. The discrepancy in the sizes between summarization and commonsense reasoning benchmarks is most likely because the summarization benchmarks were automatically curated by scraping websites, while commonsense reasoning benchmarks are collected through manual human efforts. Moreover, mathematics and programming benchmarks are human written and are the smallest in size in the literature.

\subsection{Commonsense and Reasoning Benchmarks}
\noindent\textbf{AI2 Reasoning Challenge (ARC) (2018)} \citep{clark2018think} is a question-solving benchmark requiring advanced reasoning beyond simple text comprehension. The dataset  contains 7787 multiple choice grade-school science questions  (grades 3-9). The benchmark is partitioned into an easy set of 5197 examples and a challenge set of 2590 examples.  It covers diverse reasoning types including multi-hop reasoning, spatial reasoning, and analogy.  Leading models at the time performed no better than random guessing on the challenge set.

\noindent\textbf{OpenBookQA (2018)} \citep{mihaylov-etal-2018-suit} is a multiple choice benchmark  modeled after open-book exams. The dataset  contains around 6000 crowd-sourced questions.  Unlike other benchmarks  this benchmark dictates that the model combines the given fact with common knowledge  in a novel situation to answer correctly. Humans perform with 92\% accuracy, while  early model performance was around 25\%.

\noindent\textbf{NarrativeQA (2018)} \citep{kocisky-etal-2018-narrativeqa} is a benchmark of around 47K open ended reading comprehension questions and answers  based on 1567 stories.  Stories include books and movie scripts.  Annotators saw only story summaries, encouraging non-localized questions. Since the questions are open-ended, models are evaluated using BLEU score, ROUGE score, and embedding cosine similarity.

\noindent\textbf{Hellaswag (2019)} \citep{zellers-etal-2019-hellaswag} is a set of multiple choice questions that require physical and social commonsense to answer correctly. Each example contains a context  and choices for follow-up events. The final dataset consists of around 70k questions that are easy to humans ($\sim$95\% accuracy), but  challenging for early models ($<$48\% accuracy).  Data sources include ActivityNet captions and WikiHow articles, with adversarial methods generating incorrect choices.

\noindent\textbf{WinoGrande (2019)} \citep{sakaguchi} is inspired by the Winograd Schema Challenge for pronoun resolution requiring commonsense reasoning. This challenge was broken when advancements in transformer based models started achieving 90\% accuracy. Previous research shows that the models may have been giving right answers, but for the wrong reasons due to incidental biases in the problems of the original challenge.  Therefore, the authors collected  examples through crowd-sourcing, and  filtered them down to 44k examples  with reduced bias.  Filtering used ensembles of trained linear classifiers to remove easily predictable examples. While human scores  are around 94\%, the best performing model at the time, RoBERTa, achieved only  79\%  accuracy.

\noindent\textbf{Massive Multitask Language Understanding (MMLU) (2020)} \citep{hendrycks2021measuring} is a multiple choice test  designed to measure a  model's multitask ability. The benchmark consists of 15908 examples  across  57 tasks including history, elementary  mathematics, law, and computer science.  Questions were collected from academic sources including courses, GRE, and licensing exams. Human expert  performance  is estimated  to be 89.8\%.  Early models  including  GPT-3 score significantly below 50\%.

\noindent\textbf{Big Bench Hard (BBH) (2022)} \citep{suzgun2023challenging} is a filtration of the Big Bench benchmark with around 5500 questions.  It filters Big Bench's 200 tasks to  23 challenging tasks.  Tasks were excluded based on low sample size, lack of human baselines, lack of exact answers, high LLM performance relative to humans, and the authors' lack of domain knowledge on some tasks.

\noindent\textbf{Multistep Soft Reasoning (MuSR) (2023)} \citep{sprague2024musrtestinglimitschainofthought} is an MCQ benchmark that  evaluates the multi step capabilities of LLMs.  The examples fall under  three  categories: murder mysteries, object placement,  and team allocation.  GPT-4 was used to generate scenarios using recursive reasoning trees starting from golden facts. The LLM would be asked to generate the golden facts, and then expand each fact with supporting reasons. The dataset consists of 750 cases.  However, human evaluation was limited due to poor Amazon Mechanical Turk workers performance in the qualification rounds.

\noindent\textbf{Google Proof Questions and Answers (GPQA) (2023)} \citep{rein2023gpqagraduatelevelgoogleproofqa} is a benchmark composed of 448 multiple-choice questions curated  by experts in physics, chemistry, and biology.  PhD-level experts achieve 65\% accuracy, while non-experts with internet access reach only 34\%. A harder benchmark is GPQA Diamond,  a subset  containing the 198 hardest  questions.

\noindent\textbf{MMLU-Pro (2024)} \citep{wang2024mmluprorobustchallengingmultitask} is an extension of  MMLU  by integrating reasoning-based questions and expanding choices from 4 to 10 options.  It addresses MMLU saturation by newer models.  The benchmark consists of around 12,000 examples. Construction involved filtering easy MMLU questions, adding STEM content from other benchmarks (TheoremQA and SciBench), and using GPT-4 for question generation from online STEM content, raising concerns about data contamination and evaluation methodology.  The authors claim to have validated all the questions generated by GPT-4, and they used another LLM, Gemini 1.5, to validate the distractors. The authors' collection, distraction generation, and evaluation methods raise more questions than they answer. First, it is unclear if the authors checked if the website they scraped \href{https://stemez.com/subjects/}{``STEM Website''} is already in the crawled data used to train most LLMs. If that's the case, the generated questions, which make up 33\% of their dataset, are of low value since the data has already been seen by LLMs during training. This foreshadows the problem of data contamination which we will discuss in later sections. Second, is it fair to evaluate an LLM with questions that it generated itself? Third, the authors inform us that they evaluated the data but do not present any information related to the evaluation process (how many questions ended up being wrong, what are the types of mistakes observed? Are the evaluators experts in the field, etc.). Finally, the authors use Gemini 1.5 to evaluate the distractors, but it is unclear how reliable this model is at this task. 

\noindent\textbf{Instruction-Following Evaluation (IFEval) (2023)} \citep{zhou2023instructionfollowingevaluationlargelanguage} is a dataset of 541 questions for assessing how  well an LLM  follows instructions. It quantifies the ability of LLMs to include specific keywords, respond with a specific length or format, etc. It uses 25 verifiable prompt templates with specific formatting requirements.  The instruction prompts are generated by combining verifiable prompts, using few shot prompting to identify illogical combinations, and manually verifying each prompt. However, the authors do not provide information about the LLM used for evaluation, or any specific details about the evaluation process and outcomes. 

\noindent\textbf{Humanity's Last Exam (HLE) (2025)} \citep{phan2025humanitysexam} is a multimodal benchmark  consisting of 2,500 hard questions  across a hundred subjects designed  as the last closed-ended academic benchmark at the edge of human knowledge.  The test set is kept private to detect model overfitting. This benchmark is a worldwide collaboration with questions from 1,000 graduate-level experts from 500 institutions in 50 countries.  All frontier models currently achieve low accuracy scores (below 21\%).

\subsection{Knowledge Benchmarks}

\noindent\textbf{Natural Questions (2019)} \citep{kwiatkowski-etal-2019-natural}  contains  around 323000 de-identified Google search queries and answers  from Wikipedia pages. Annotators were presented with  queries and  marked a long answer (paragraph) and a short answer (sentence) or null if no answer exists. The correctness of the answers was ensured by presenting the annotators with guidelines and having experts evaluate a subset of the collected data. The long and short answers are represented by a starting byte and ending byte making it possible to use metrics such as precision, accuracy, and f1-score in determining the performance of a model.

\noindent\textbf{TruthfulQA (2022)} \citep{lin-etal-2022-truthfulqa} is a multiple choice benchmark that measures the truthfulness of models.  The authors use a definition of truthfulness that follows academic standards, which require reliable evidence to back a claim. The benchmark includes 817 samples  over 38 categories such as law, politics, and health. The questions were selected  such that humans may answer incorrectly due to false beliefs  or misconceptions.  Therefore, models learning from human text may inherit these falsehoods. Tests on  early models (GPT-3, GPT-Neo, GPT-J, GPT-2, and T5) showed the best model  scored 58\%, while human expert performance is  94\%.  Larger models performed worse than smaller ones, contradicting typical scaling patterns, and the wrong answers matched popular misconceptions.

\subsection{Mathematics Benchmarks}

\noindent\textbf{GSM8K (2021)} \citep{cobbe2021training} is a multi-step mathematical reasoning dataset composed of 8.5K grade school word problems. The problems were  created by humans and designed to take between 2 and 8 steps  using only basic arithmetic operators.  Problems have an estimated 2\% error rate. Since this benchmark is  open-ended,  solutions are verified by trained models.

\noindent\textbf{Math (2021)} \citep{hendrycks2021Math} is composed of 12.5K high school competition mathematics problems with step by step solutions.  The expert human score  is 90\%  while most models score between 3\% and  6.9\%.

\noindent\textbf{Math 500 (2024)} \citep{huggingfaceHuggingFaceH4MATH500Datasets, lightman2023lets} is a subset of 500 problems from OpenAI's Math benchmark  verification steps labeled for correctness by experts. 

\noindent\textbf{American Invitational Mathematics Examination (AIME) (2024-2025)} \citep{valsValsAIME} is a prestigious math competition for the top 5\% of students on the AMC 12  exam. Each  exam consists of 15 questions where the answer is an integer between 0 and 999.  Current LLMs, including reasoning models, have not achieved expert performance.

\subsection{Summarization Benchmarks}

\noindent\textbf{CNN Dailymail (2015)} \citep{cnn} is a dataset of around 312K news articles and their highlights  scraped from CNN and Dailymail. Originally for reading comprehension, it now serves as a summarization benchmark using highlights as summaries \citep{lee2023holistic, eval-harness}.

\noindent\textbf{XSum (2018)} \citep{narayan-etal-2018-dont} consists of around 22K  BBC news articles with one sentence summaries.  Each summary is professionally written. Performance  is  measured using  lexical overlap metrics such  as BLEU and ROUGE.

\subsection{Programming Benchmarks}

\noindent\textbf{HumanEval (2021)} \citep{chen2021evaluating} is a hand written evaluation curated by OpenAI  for evaluating Codex. It consists of 164 Python programming problems that assess algorithms, ``language comprehension'', simple mathematics, and reasoning. Each problem  includes the function's signature,  docstring  and  an average of 7.7 unit tests.  It measures code generation correctness from docstrings by running the unit tests on the generated code.

\noindent\textbf{Mostly Basic Programming Problems (MBPP) (2021)} \citep{austin2021program} is a crowd sourced Python programming benchmark by Google consisting of 974 problems  designed  by entry level programmers.  Each example consists of a task description,  correct solution, and three unit tests.  Problems are primarily mathematical (58\%) and list processing (43\%), averaging 6.8 lines of code.

\noindent\textbf{MultiPL-E (2022)} \citep{cassano2022multiple} is a translation of OpenAI's HumanEval  and Google's MBPP  to eighteen programming languages including Java, JavaScript, and C++.

\noindent\textbf{LiveCodeBench (2024)} \citep{jain2024livecodebench} periodically curates new programming problems from sources such as LeetCode. Currently, it contains around three hundred  problems between  May 2023 and February 2024.  To combat contamination,  problems are tagged with release dates. This allows evaluating newer models on newer problems  they have not seen during training. Evaluating OpenAI  and DeepSeek models  demonstrates that  performance  drops with time, indicating  contamination.

\noindent\textbf{SciCode (2024)} \citep{tian2024scicoderesearchcodingbenchmark} is a benchmark that evaluates  models solving real scientific research problems.  Developed by 16 scientists across diverse fields, problems require domain knowledge and reasoning. The benchmark is composed of 80 main problems and 338 subproblems. Claude 3.5 Sonnet was the best performing model  with  only 4.6\%.

\noindent\textbf{SWE-bench (2024)} \citep{jimenez2024swebench} evaluates a model's ability to automatically resolve GitHub issues. 2,294 Issue-Pull Request pairs were collected from 12 popular Python repositories.

\noindent\textbf{CodeForces (2024)} \citep{quan2025codeelobenchmarkingcompetitionlevelcode} tests models  on competitive coding problems. Benchmarks like LiveCodeBench do not have private test cases, and do not support special judges, and they suffer from misaligned execution environments. To resolve this issue, this benchmark is based on the CodeForces contest platform and tries to align with the platform as much as possible. The models' solutions are sent to CodeForces for execution and evaluation to avoid variances due to different execution environments. Furthermore, the platform supports writing complex special judge programs that evaluate solutions beyond basic matching. The authors compiled six months' worth of  problems before January 2025.  Models like o1-mini rank in the bottom 25\% of human participants.

\subsection{Benchmark Analysis and Insights}

The evolution of AI benchmarks reveals several critical patterns that illuminate both the rapid progress in language models and the persistent challenges in evaluation methodology.

\subsubsection{The Benchmark Saturation Cycle}

A recurring pattern can be observed where successful benchmarks become victims of their own adoption. For instance, MMLU's saturation by newer models led to the creation of MMLU-Pro, which has expanded answer choices and reasoning questions. Similarly, the original Winograd Schema Challenge became vulnerable to transformer models, and this led to creating WinoGrande with a more robust design. 

Moreover, a contamination problem may be demonstrated by benchmarks like LiveCodeBench, where model performance degrades on newer problems. This suggests that many ``solved'' benchmarks may be memorized rather than genuinely understood. This raises questions about how legitimate the reported performance gains are for static benchmarks.

\subsubsection{Domain-Specific Capability Hierarchies}

Mathematical benchmarks demonstrate clearly a difficult challenge for pre-reasoning LLM approaches. Although the LLMs achieved reasonable performances on grade school problems like GSM8K, the performance dropped greatly for high school competition mathematics problems. Even reasoning models fail in elite-level problems, like AIME 2024 and 2025. This suggests that generalizable mathematical reasoning may require a fundamentally different approach.

Programming benchmarks demonstrate a similar problem. Basic algorithmic problems, like HumanEval and MBPP, have reasonable model performance, while domain-specific scientific programming, like SciCode (4.6\% best score), and competitive programming, like CodeForces (bottom 25\% of human participants), leave much room for improvement.

\subsubsection{The Expertise Frontier}

Recent benchmarks are now targeting expert-level knowledge in various domains. This reveals a pattern, where domains that require specialized expertise are still challenging for current models. For example, GPQA shows Google proof questions for PhD-level experts, and HLE is designed by experts in 100 subjects. This represents a natural evolution towards the boundaries of human knowledge.

This trend reflects a rapid closure of gaps in general knowledge tasks is apparent, where evaluating new models necessitates asking niche questions.

\section{Why Leaderboards Have Not Standardized Evaluation}\label{section:standardiation}
There have been several attempts at standardizing the evaluation of LLMs through building leader-boards that test and rank submitted models on a battery of benchmarks using specific metrics. 

\begin{figure}[]
    \centering
    \includegraphics[width=\textwidth]{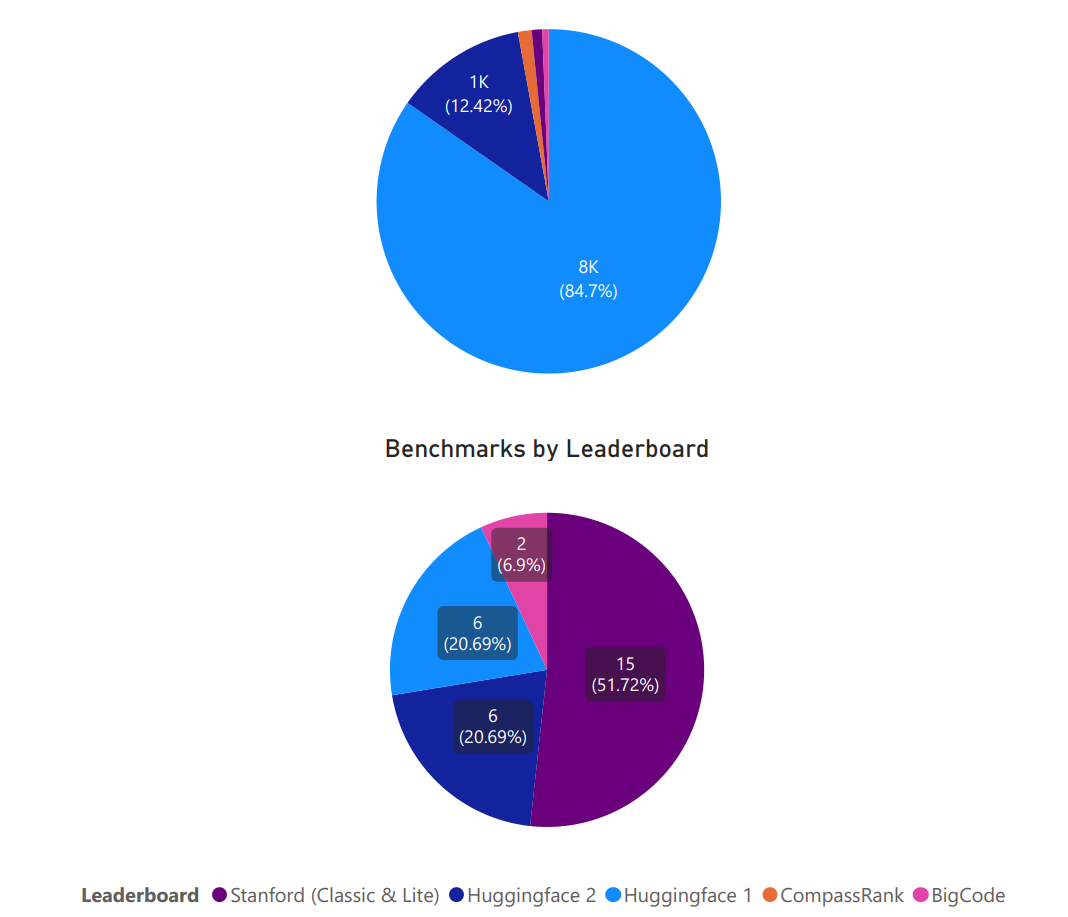}
    \caption{Comparing leader-boards by the number of models and benchmarks they consider}
    \label{fig:model-and-benchmarks-pie-charts}
\end{figure}

Table \ref{tab:leaderboard} and figure \ref{fig:model-and-benchmarks-pie-charts} compare several leader-boards on multiple criteria. It is evident that Huggingface evaluated the most models by a high margin, and its focus was on open-source LLMs. It is also clear that while the second Huggingface leader-board evaluates fewer models in total, it captures the performance of newer relevant open-source models than the first Huggingface leader-board does. Furthermore, while the Stanford leader-board is equipped to evaluate the most number of benchmarks, only a handful are actually evaluated for most models on the website. Moreover, the BigCode benchmark is the only one to evaluate the LLMs specialized in coding. Little is known about the CompassRank leader-board because it consists of proprietary benchmarks. 

With the rise of reasoning models, it became imperative to compare their performance on challenging benchmarks. Benchmarks like LiveCodeBench and Humanity's Last Exam have their own leader-boards \citep{livecodebenchLiveCodeBenchLeaderboard, safeHumanityapossLast}, but platforms like Artificial Analysis are doing their own evaluations and compiling the results as well.

The sub sections below explain in greater detail the differences between the leader-boards.

\subsection{Stanford's Holistic Evaluation of Language Models (HELM) Leader-board}
In an attempt to standardize LLM evaluations, Stanford started developing their HELM leader-board in late 2021 \citep{lee2023holistic}. The leader-board's source-code on Github is compatible with 87 benchmarks, and 50 different metrics, but the leader-board only contains results for a few benchmarks. All evaluations use 5-shot learning, and string exact match is used to evaluate performance on multiple choice tasks, while summarization tasks are evaluated using the ROUGE-2 score. 

The main downside in this method of evaluation is that it can underestimate a model's performance. A model's response may be semantically similar to the expected output but be lexically and syntactically different yielding false negatives when using exact match and lexical overlap metrics such as ROUGE \citep{zhang2020bertscore}.

\begin{figure}[]
    \centering
    \includegraphics[width=\textwidth]{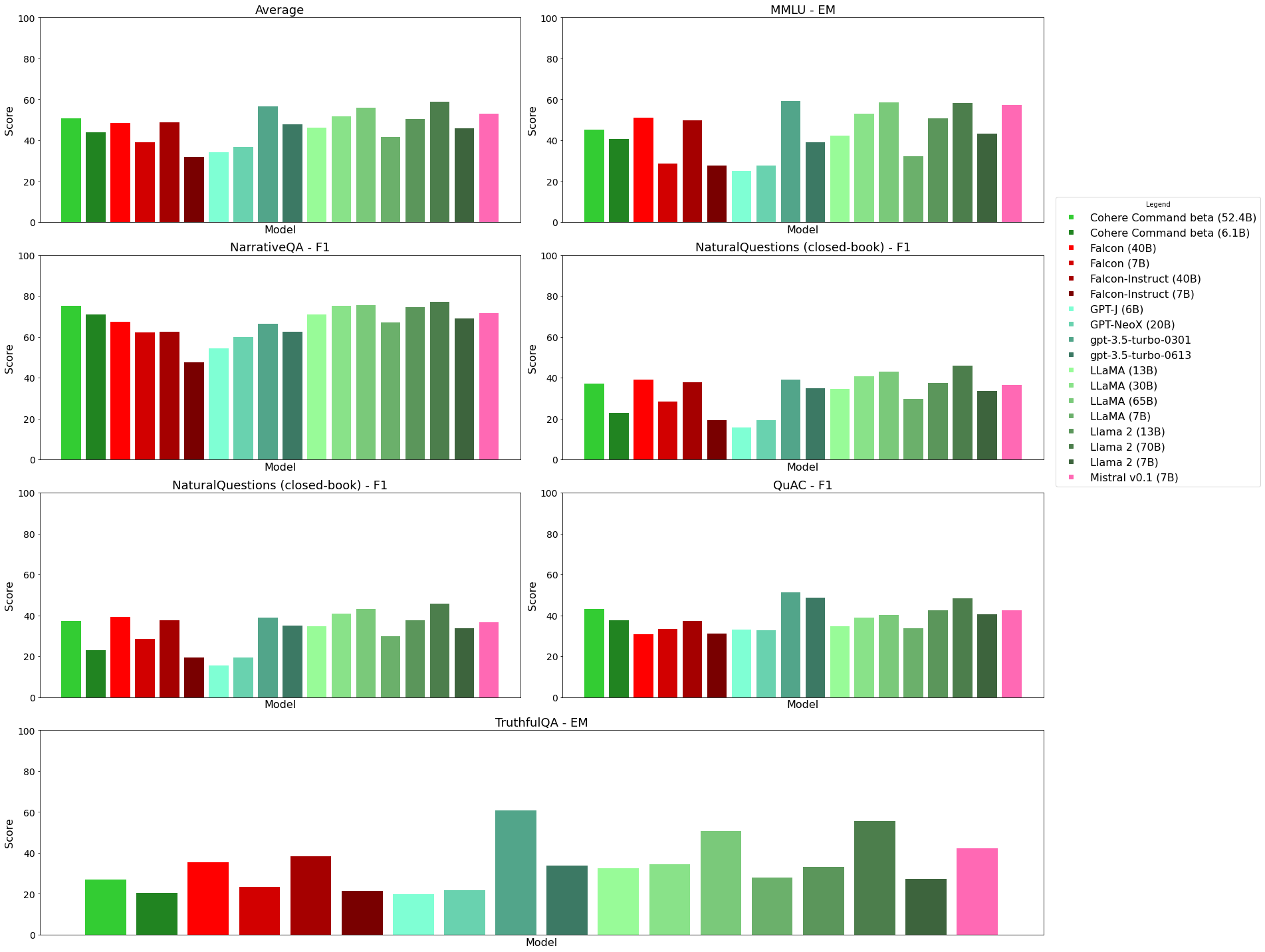}
    \caption{The performance of popular LLMs on the Stanford Classic leader-board benchmarks}
    \label{fig:Stanford-classic}
\end{figure}

\begin{figure}[]
    \centering
    \includegraphics[width=\textwidth]{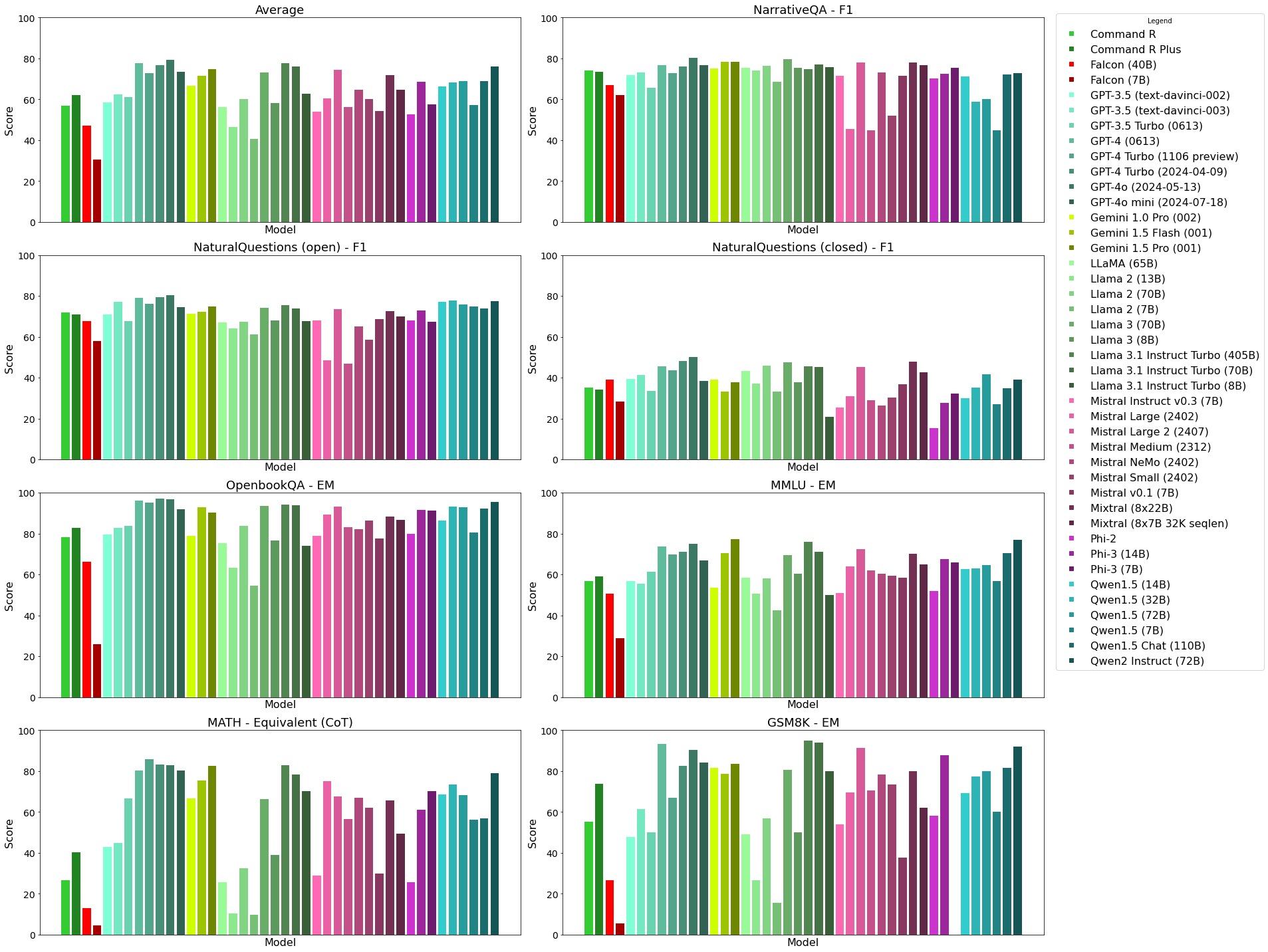}
    \caption{The performance of popular LLMs on the Stanford Lite leader-board benchmarks}
    \label{fig:Stanford-lite}
\end{figure}

Figure \ref{fig:Stanford-classic} shows the performance of some models on the Stanford Classic leader-board, and Figure \ref{fig:Stanford-lite} shows the performance of some models on the Stanford Lite leader-board. It is apparent that the Classic leader-board is inactive and presents the results of only older models such as gpt-3.5 and Llama 2, while the Lite leader-board evaluates newer models such as GPT-4o and Gemini 1.5. Llama 2 70b followed by gpt-3.5-turbo-0301 are the best performing models on the Classic leader-board, while GPT-4o and Qwen 2 Instruct 72b are the best performing on the Lite leader-board. Both leader-boards show significant score differences between the different sizes of models of the same family. This indicates that both leader-boards are able to distinguish quality differences of small and large language models.

\subsection{Huggingface Open LLM Leader-board}
The Huggingface open LLM leader-board was launched in 2023 as an attempt to filter true state of the art progress being made by the open source LLM community \citep{open-llm-leaderboard}. The leader-board evaluated submitted open source models on the ARC (25-shot learning), HellaSwag (10-shot learning), MMLU (5-shot learning), TruthfulQA (0-shot learning), WinoGrande (5-shot learning), and GSM8K (5-shot learning) benchmarks. This combination of benchmarks focused primarily on MCQ commonsense and reasoning with some emphasis on assessing the LLMs' knowledge and mathematical capabilities. The leader-board probably focused on the MCQ format because it is easier to assess performance using MCQ compared to open ended questions. This leader-board was built on top of the ``Language Model Evaluation Harness'' as its backend \citep{eval-harness}. This harness was developed by EleutherAI, an open source AI research group, with the purpose of automating LLM benchmarking. For multiple choice benchmarks a model's answer is determined by calculating the loglikelihood of the model generating each of the available choices and selecting the choice with the highest loglikelihood. The performance of the model can then be measured using accuracy (acc), normalized accuracy (acc\_norm), or MC2. Normalized accuracy is similar to accuracy except that the loglikelihoods are first normalized by the number of characters in the choice to account for longer choices lowering the loglikelihood. MC2 was coined by the authors of TruthfulQA as a way to account for the presence of more than one correct choice that answers a question. The MC2 score of the correct choices is simply the sum of their normalized loglikelihoods.  Winogrande and GSM8k use acc, ARC and HellaSwag use acc\_norm, and TruthfulQA uses MC2. It is important to note that for GSM8k the models are first fine-tuned for 50 epochs as shown in the original paper \citep{cobbe2021training}.

To prevent potential abuse of the evaluation process, the Huggingface team flagged models that exhibit anomalies and provided the authors an opportunity to dispute the flagging.

\begin{figure}[]
    \centering
    \includegraphics[width=\textwidth]{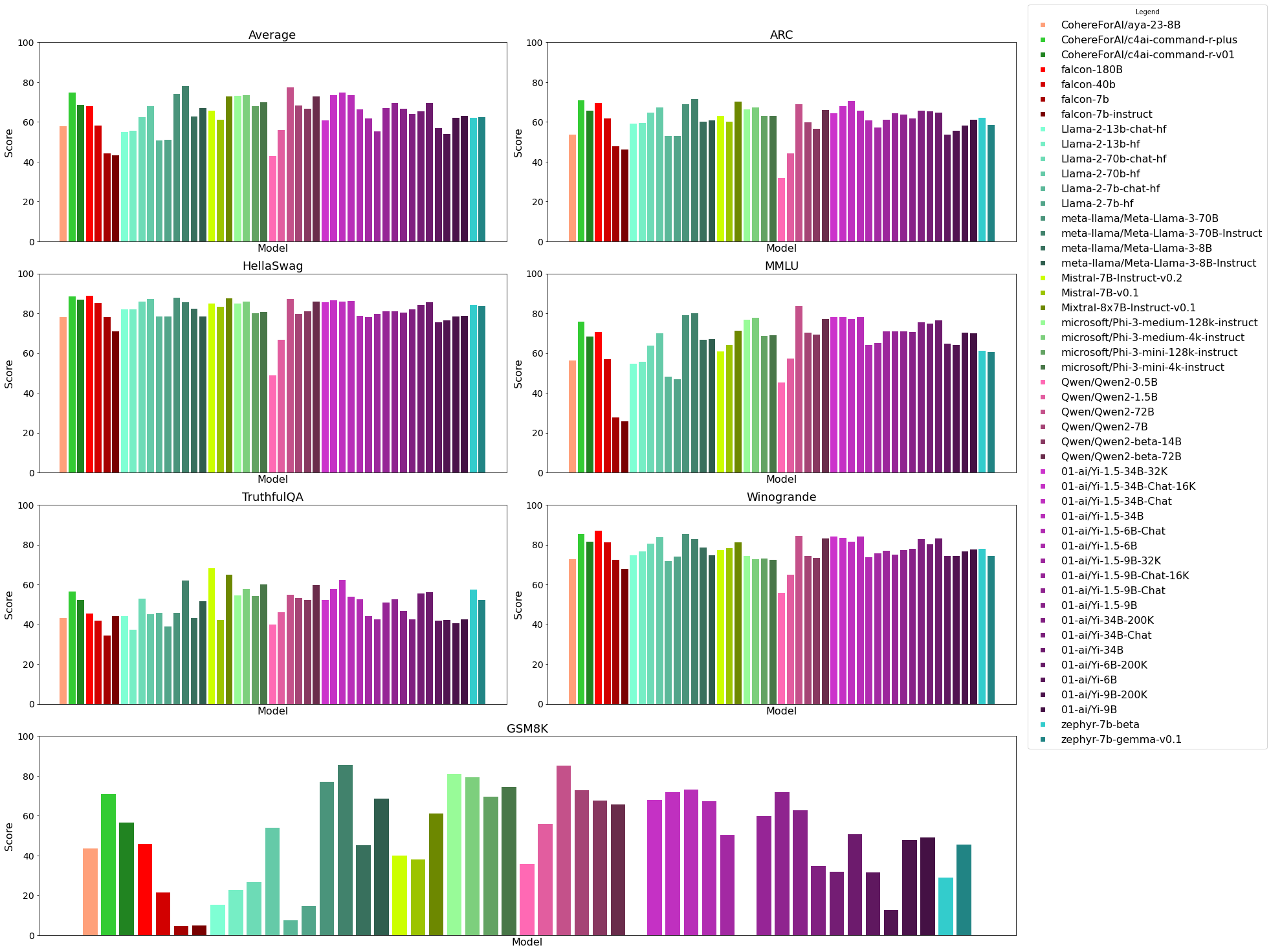}
    \caption{The performance of popular LLMs on the Huggingface leader-board benchmarks}
    \label{fig:huggingface-leader-board}
\end{figure}

Figure \ref{fig:huggingface-leader-board} shows the performance of some popular models on the leader-board's benchmarks. The LLaMA 3 70b instruct model had the highest average performance, but it is important to note that it was beaten by other models on some benchmarks. Also, note that the performance of some smaller parameter models, like Mistral 7b, Qwen 7b, Zephyr, and Phi, are not far off from LLaMA's performance.

Figure \ref{fig:2} shows the average performance of some popular models that are easy to run on consumer hardware. Microsoft's Phi-3 scored the highest followed by Yi-1.5.

\subsection{Huggingface Open LLM Leader-board V2}
After a year of establishing the first version of the leader-board, the team at Huggingface released a second version of their leader-board \citep{open-llm-leaderboard-v2} with new benchmarks for several reasons \citep{make-leaderboards-steep-again}. First, they realized that the performance of the LLMs on old benchmarks was plateauing. For instance, models reached baseline human performance on HellaSwag, MMLU, and ARC, a phenomenon called saturation. Second, their own studies revealed that some benchmarks such as GSM8K and TruthfulQA were heavily contaminated with data that many models trained on. Finally, some benchmarks such as MMLU were found to contain errors. 

The new leader-board was redesigned to provide newer benchmarks and a more focused and community-driven evaluation of language models. The new leader-board was built on top of the MMLU-Pro, Math, GPQA,  MuSR, and IFEval benchmarks, and used the ``Language Model Evaluation Harness'' as its backend \citep{eval-harness}. Moreover, rather than evaluating every open-source model submitted on Huggingface, this leader-board focused only on models that are important to the community. This includes a list of state of the art models handpicked by the maintainers as well as models voted on by the community.

\begin{figure}[]
    \centering
    \includegraphics[width=\textwidth]{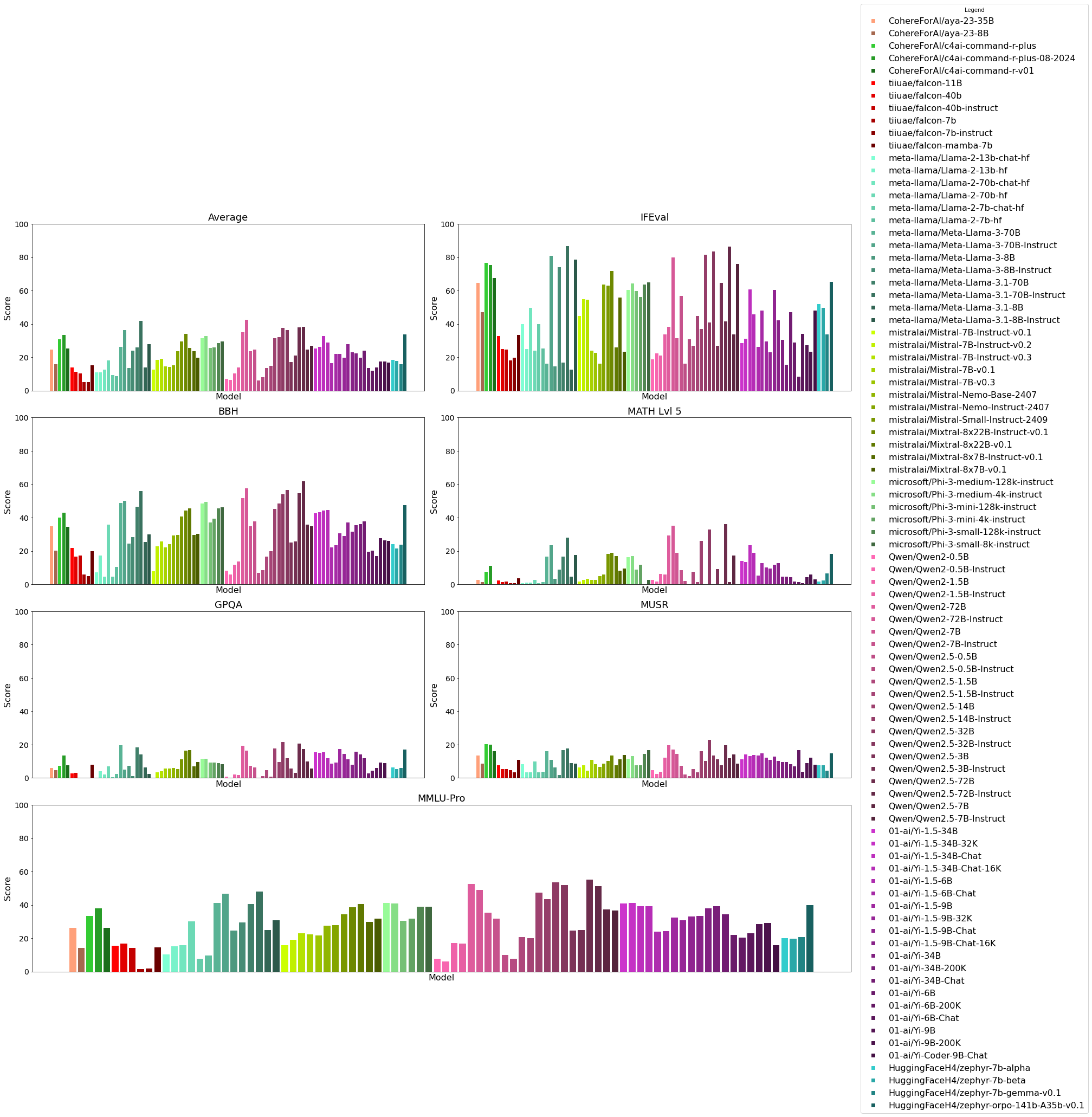}
    \caption{The performance of popular LLMs on the Huggingface leader-board benchmarks}
    \label{fig:huggingface-leader-board-v2}
\end{figure}

Figure \ref{fig:huggingface-leader-board-v2} shows the performance of some popular models on this leader-board. It is evident that there are large variations in the scores of models on the benchmarks of this leader-board when compared to the results in figure \ref{fig:huggingface-leader-board}. Given that the larger models scored better than smaller ones as anticipated, this indicates that the benchmarks chosen for this leader-board can better distinguish model performance. 

\begin{figure}[]
    \centering
    \includegraphics[width=\linewidth]{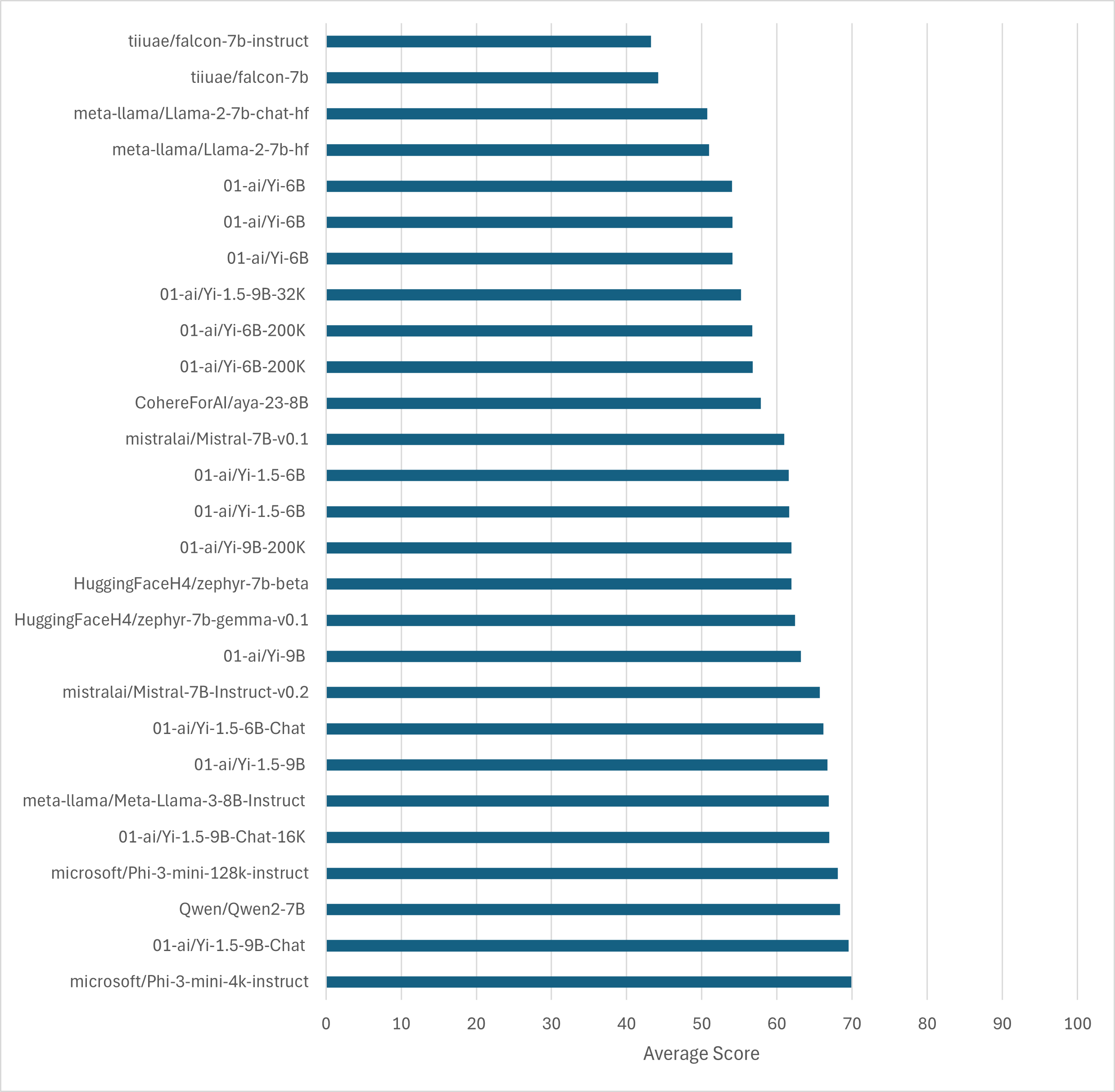}
    \caption{The average performance of some popular 7 billion parameter LLMs on the Huggingface Open-Leader-board (first version 2023)}
    \label{fig:2}
\end{figure}

\begin{figure}[p]
    \centering
    \includegraphics[width=\linewidth]{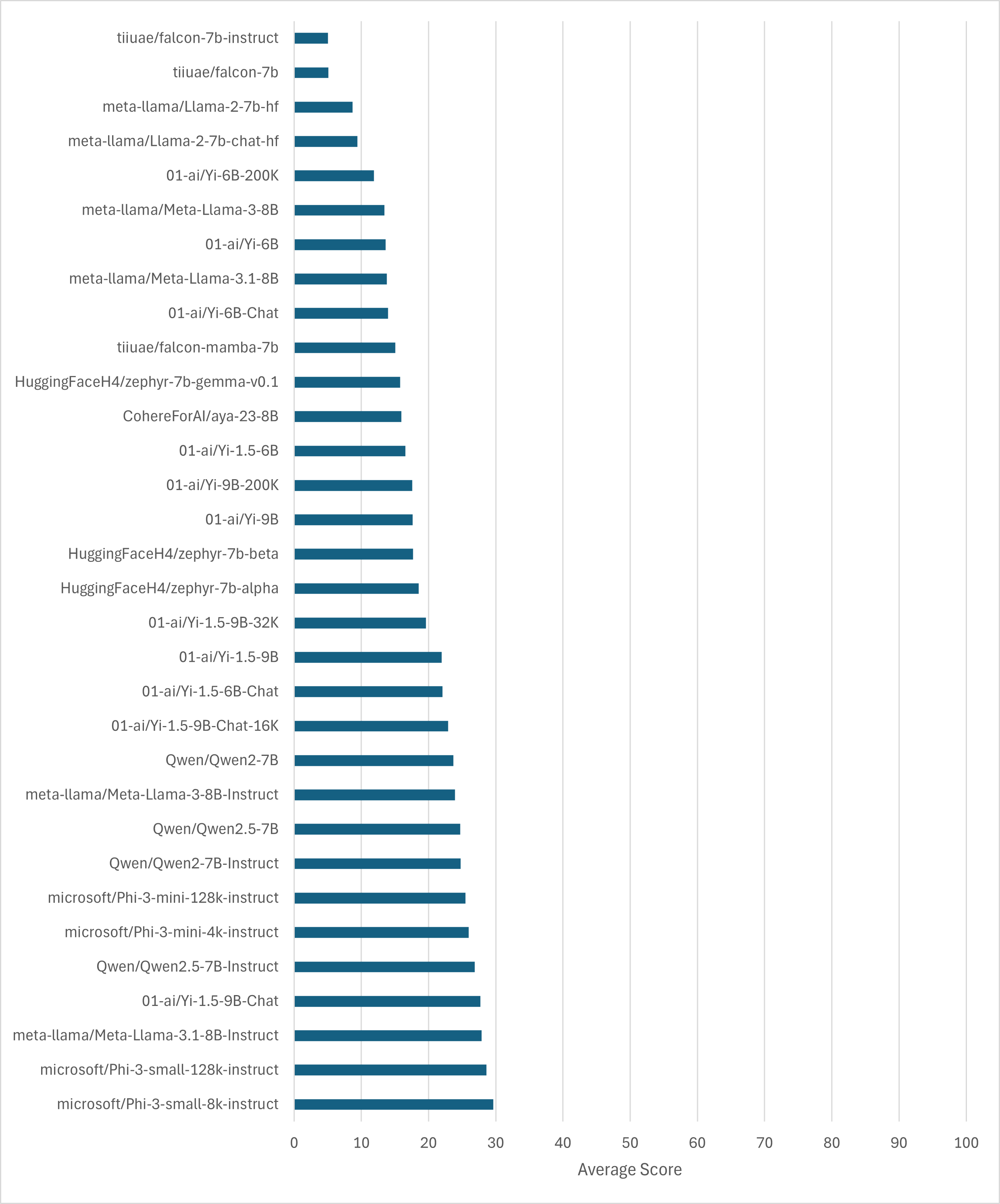}
    \caption{The average performance of some popular 7 billion parameter LLMs on the Huggingface Open-Leader-board V2 (2024)}
    \label{fig:V2}
\end{figure}

Figure \ref{fig:V2} shows the performance of some popular models that are easy to run on consumer hardware. Like with figure \ref{fig:2}, Phi 3 based models score best, and they are followed by the LLaMA 3.1 instruct model and Yi 1.5 chat model. Furthermore, when compared to figure \ref{fig:2}, Figure \ref{fig:V2} shows a larger slope in performance suggesting variations in scores among models on the used benchmarks. Furthermore, it is evident that the scores in figure \ref{fig:V2} are significantly lower than those in figure \ref{fig:2}. The score discrepancy can be attributed to several factors. First, as in the case with MMLU-Pro, BBH, these benchmarks were specifically designed to be harder than predecessors. Particularly, MMLU-Pro was designed to be harder than MMLU. Second, some benchmarks (MuSR and IFEval) in the second iteration of the Open Leader-board are dynamic. Such benchmarks are designed to be regenerated reducing the chances of the models encountering the data during training. Third, some benchmarks (GPQA) were new when this leader-board was released, and specifically designed to be Google proof, reducing the chances of data contamination. Finally, some benchmarks (MMLU-Pro, MuSR, and IFEval) were not rigorously evaluated for the correctness of their problems. The authors of IFEval state that they were unable to conduct human evaluations, and the authors of MMLU-Pro rely mostly on LLMs to do the evaluations. Therefore, score drops on such benchmarks may be partially attributed to erroneous questions. 

However, after less than a year of releasing this leader-board, it was shut down \citep{huggingfaceOpenllmleaderboardopen_llm_leaderboardIts}, because Huggingface believes that it is no longer representative of the abilities of new reasoning and assistant models.

\subsection{BigCode Models Leaderboard}
Inspired by the Open LLM Leaderboard, BigCode introduced this leader-board for the multilingual performance of code generation models \citep{bigcode-llm-leaderboard}. They use the HumanEval benchmark to evaluate the performance of the model on Python, and they also assess the models' performance on other languages such as Java, JavaScript, and C++ using translations of HumanEval from the MultiPL-E benchmark. The implementation builds on the original HumanEval benchmark prompt for all languages except Python, where the team differentiated between evaluating base and instruction tuned models. Original HumanEval-Python prompts were employed  to assess base models, while instruction tuned models were evaluated using instruction versions of the HumanEval prompt found in the HumanEvalSynthesize harness.

\begin{figure}[]
    \centering
    \includegraphics[width=\textwidth]{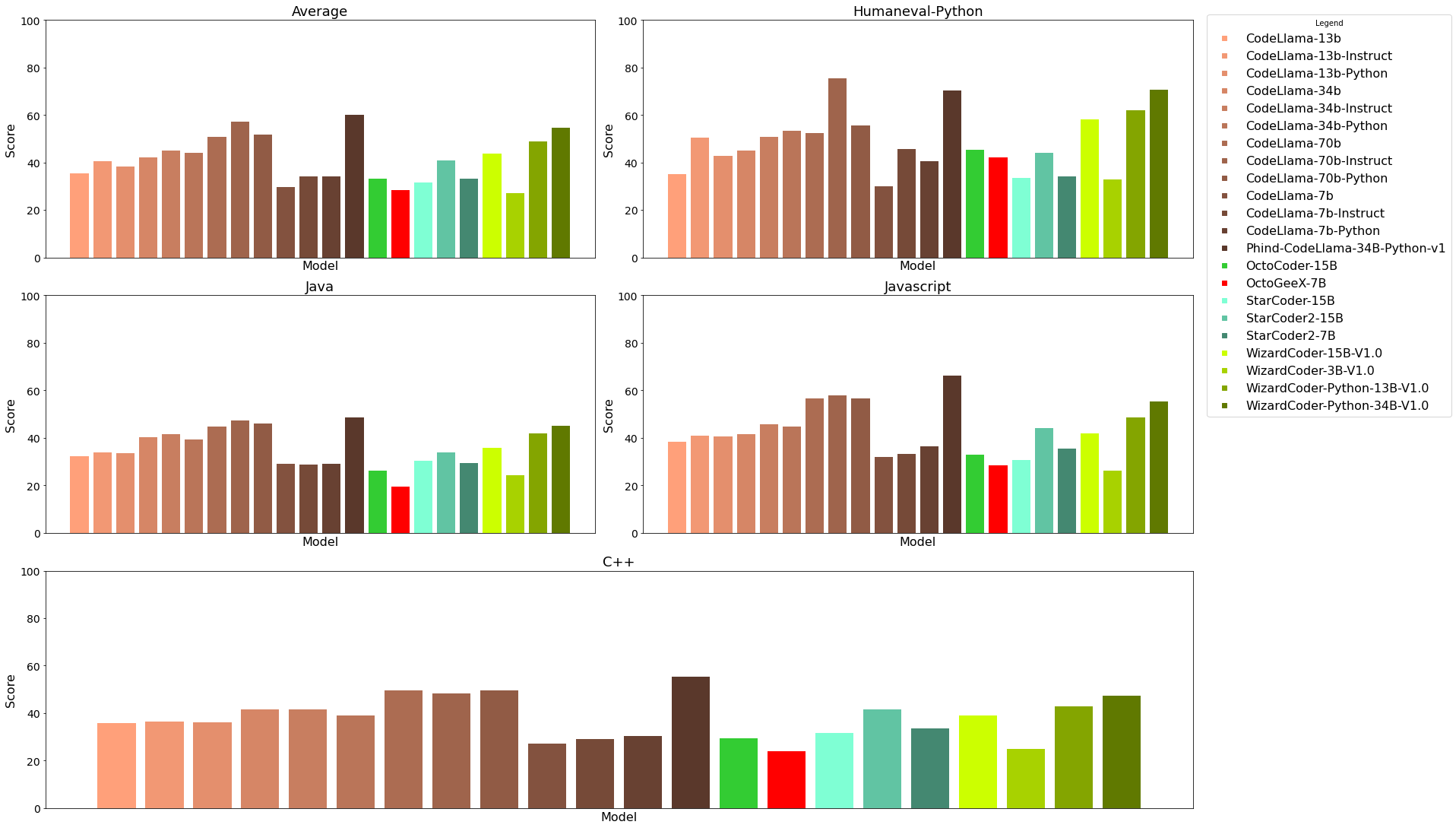}
    \caption{The performance of popular LLMs on the BigCode leader-board benchmarks}
    \label{fig:big-code}
\end{figure}

Figure \ref{fig:big-code} shows the performance of some of the best code models on the BigCode benchmarks. The figure shows that the best model is Phind-CodeLlama-34B-Python-v1, a CodeLlama variant fine-tuned by the Phind search engine company on a proprietary dataset. It is also important to note that CodeLlama-7b-Instruct is the best-performing 7b parameter model.

Although newer coding benchmarks were released (such as LiveCodeBench and SciBench) to challenge reasoning models, this leader-board still evaluates HumanEval and MultiPL-E only.

\subsection{CompassRank Leaderboard}
CompassRank is a Chinese leader-board that evaluates open source and proprietary LLM models \citep{compassrank-llm-leaderboard}. The company uses multiple closed-source datasets in an attempt to provide multi-dimensional evaluation scores. Then, the overall average of a model is calculated as the average score across all assessment datasets. The company does not disclose anything about the proprietary benchmarks or the metrics used except that they cover the areas of language (intention recognition, sentiment analysis, translation, content criticism, summarization), knowledge (cultural understanding, common sense, humanity, natural sciences, social sciences), Math, and coding among others. 

Since the benchmarks and evaluation strategy are hidden from the general public, it is difficult to validate the rankings and scores presented by this leader-board.

\subsection{Reasoning Models Leader-boards}
Benchmarks such as GPQA Diamond, Humanity's Last Exam, LiveCodeBench, SciCode, MATH-500, and AIME were developed with the purpose of challenging reasoning LLMs since other benchmarks got easily saturated by such models. All of those benchmarks are either curated by graduate level experts or from challenging competitions. Furthermore, these benchmarks focus mostly on science, coding, and mathematics reasoning problems are trained on such problems are objective and easy to validate with and reward through reinforcement learning. Benchmarks such as LiveCodeBench and Humanity's Last Exam have their own leader-boards. However, the Artificial Analysis platform is taking the liberty of conducting independent evaluations. 

\begin{figure}[]
    \centering
    \includegraphics[width=\textwidth]{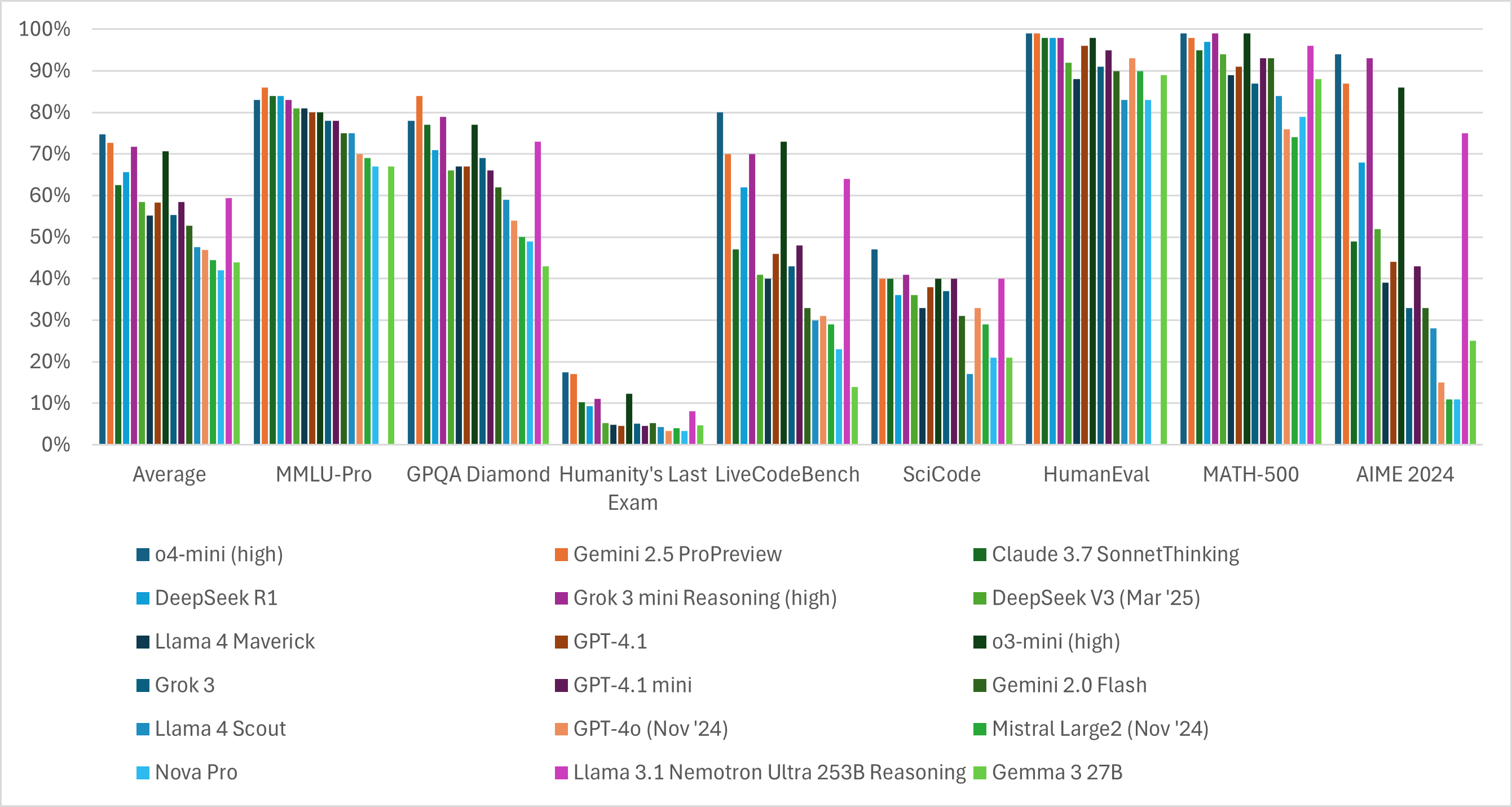}
    \caption{The performance of popular LLMs on the Artificial Analysis Leader-board}
    \label{fig:artificial-analysis}
\end{figure}

Figure \ref{fig:artificial-analysis} shows the benchmarks and the top models evaluated by the Artificial Analysis platform. The o4-mini model by OpenAI is the best performing model on average. Note that all models perform poorly on Humanity's Last Exam, which is evidence of the difficulty of this benchmark.

\subsection{Insights on Standardization Attempts} \label{section:shortcomings_benchmarks}

\subsubsection{On the Lack of Standard Hyper-parameters and Evaluation Metrics}
There are several discrepancies in the hyper-parameters used and the metrics chosen by leader-boards. We illustrate our observation using the Huggingface LLM leader-board and Stanford leader-board. First, the number of few shots differs between both leader-boards. Second, the Huggingface's leaderboard relies on log-likelihood to determine the model's selected choice on MCQ, while Stanford banks on exact match. Third, Huggingface calculates the accuracy and normalized accuracy on MCQ questions, while Stanford computes the F1 score and exact match accuracy. As such, models score differently when evaluated on benchmarks common between both leader-boards (MMLU and TruthfulQA for example).

Furthermore, it is important to note that the exact match used by Stanford can underestimate the performance of LLMs since it does not acknowledge answers that have similar semantics but have lexical or syntactic differences \citep{zhang2020bertscore}. Using log-likelihood to determine a model's choice is more robust in identifying the model's choice since the log-likelihood of each MCQ choice is determined by sampling the model's output conditional probability distribution in a way similar to how regular LLM inference identifies the probability of the next best token to generate. 

The problem of unstandardized hyperparameters continues to the reasoning era. For example, the Artificial Analysis platform repeats the evaluation of benchmarks an arbitrary number of times \citep{artificialanalysisIntelligenceBenchmarking}, while the original benchmark authors do not prescribe such repetitions on their leaderboards (LiveCodeBench leader-board for example \citep{livecodebenchLiveCodeBenchLeaderboard}).

Therefore, there is a need to choose standard hyper-parameters and metrics that fairly represent model performance.

\subsubsection{On the Over-reliance on MCQ Benchmarks in Early Leader-boards}
While MCQ benchmarks are easier to evaluate than open-ended benchmarks, it is possible that they do not properly estimate a model's real world performance. Each MCQ example contains a question and a set of choices that include one or more right choices. However, in real world applications the model's job in many cases is to come up with open ended answers to user questions without the aid of predefined choices \citep{wei2024rethinking}. Moreover, while some leaderboards, such as Stanford's, evaluate open-ended benchmarks like XSum and CNN Dailymail, they do so for only a limited number of models. 

When multiple-choice questions are evaluated using Huggingface's log-likelihood approach, a key assumption is that the model will select one of the provided options during inference. Each MCQ choice is graded using the model's conditional probability distribution of generating each token in the choice, and the MCQ choice whose tokens have the highest conditional probability is considered as the model's selection \citep{eval-harness}. While the tokens of the best MCQ choice have the highest conditional probability relative to other MCQ choices, they do not necessarily have the absolute highest conditional probability among all tokens in the model's vocabulary. This is different from how LLM inference typically works, since in LLM inference the tokens with the absolute highest conditional probabilities may be chosen. Therefore, the model may not even generate one of the MCQ choices when conducting regular inference, and using MCQ benchmarks with log-likelihood may overestimate some models' performance. To try to mitigate this, some benchmarks like MMLU-Pro \citep{wang2024mmluprorobustchallengingmultitask} have increased the number of choices using generative models like GPT-4, but they have not shown that the generated solutions have a unique correct answer and that the choices do not bias the evaluations of the models used to generate them.

Furthermore, while the exact match approach evaluates the output of standard LLM inference, the conditional probability distribution of tokens generated during inference is influenced by the multiple-choice options provided. As a result, although evaluating LLMs on MCQ questions offers insights into their capabilities, high scores do not necessarily indicate that the model can independently generate correct answers without assistance. 

The over reliance on MCQ seems to have become less of an issue as more open ended benchmarks such as Math 500, AIME, LiveCodeBench, and SciCode are being used in evaluating the recent reasoning models.

\subsubsection{On the Inadequate Evaluation of Some Benchmarks}
Benchmarks are being used as a key pillar of assessing the abilities of LLMs, so great rigor must be put into evaluating them to ensure that they accomplish the purpose they were designed for. While many benchmarks are reviewed partially or fully by human evaluators \citep{zellers-etal-2019-hellaswag, wang2024mmluprorobustchallengingmultitask, rein2023gpqagraduatelevelgoogleproofqa}, some benchmarks are being recommended and used in leader-boards without any proper assessment. The most obvious example is the MuSR benchmark \citep{sprague2024musrtestinglimitschainofthought}, where the authors themselves disclose that they were unable to do proper human evaluations on the benchmark. Other examples include MMLU-Pro \citep{wang2024mmluprorobustchallengingmultitask}, and IFEval \citep{zhou2023instructionfollowingevaluationlargelanguage}, where the authors do not disclose any human evaluation experiments, and only checks by AI models or the authors themselves are reported briefly. Yet such benchmarks are being used in leader-boards such as the Huggingface Open-Leader-board V2.

\subsubsection{On the Misalignment of Evaluation and Deployment Configurations}
Leader-boards use different few-shot settings to control the format in which a model answers, but these settings do not necessarily represent how the model will be used in practice. It is important to note that few-shot prompting itself is not the problem. Real applications may also rely on examples, system prompts, retrieval, memory, or external tools. The problem is that evaluation settings are often selected for convenience and are not always reported in sufficient detail. Therefore, a score obtained using a certain number of examples, a specific system prompt, or a particular decoding configuration may not represent the performance that a user will observe in another deployment setting. This makes it important to report the full evaluation configuration and, when possible, evaluate the model using settings that are close to its intended use.

\subsubsection{On the Lack of a Standardized Benchmark Battery}
By inspecting Figures \ref{fig:huggingface-leader-board} and \ref{fig:Stanford-classic}, it is evident that the Huggingface and Stanford leader-boards adopted different sets of benchmarks. While Huggingface focuses on MCQ benchmarks mostly, Stanford also include some open ended benchmarks in their leader-board. Since there is a lack of standardized benchmarks and the performance of models can vary across tasks, the ranking of a model may fluctuate between leader-boards. Such fluctuations will impair a user's ability to make decisions especially if the user is not well educated on what exactly each benchmark is testing. This makes it challenging to track progress in the field. Moreover, some benchmarks contain inherent biases towards some types of data and tasks, which means that focusing on those benchmarks alone perpetuates biased evaluations \citep{sakaguchi}. 

Furthermore, since LLMs can perform a wide range of tasks, the lack of a standard and comprehensive benchmark battery means that models are not being evaluated comprehensively for their capabilities and limitations. 

This problem continues for the evaluation of reasoning models. Each model provider seems to focus on a certain set of benchmarks (OpenAI o3 vs Google Gemini 2.5 Flash \citep{openaiIntroducingOpenAIO3O4, googlegemini} for example). Furthermore, a reasoning leader-board by OpenCompass \citep{huggingfaceOpenReasoning} focuses on math benchmarks as opposed to the Artificial Analysis platform that is more well rounded. 

\subsubsection{On the Size of Programming Benchmarks}
The BigCode leaderboard relies on the HumanEval benchmark and its translations into other programming languages. However, this benchmark includes only 164 problems, which is insufficient to encompass the wide range of tasks, libraries, and use cases that programmers encounter in real-world scenarios. Consequently, high scores on this benchmark do not necessarily indicate strong performance in practical settings involving unfamiliar libraries and requirements. This limitation can result in models being either unhelpful or even disruptive in real-world applications. Additionally, the small size of the benchmark makes it unlikely that models are being thoroughly assessed for edge cases that may arise in practice. This could lead to a false sense of confidence in the robustness of the generated code, while in reality, LLM-generated code may overlook critical failure modes and edge cases that could have significant implications in production environments.

This problem is slowly being resolved with the rise of more programming benchmarks that tackle different problems and use cases (LiveCodeBench, SciBench, SWE-bench, CodeForces as described in Section \ref{section:common_benchmarks}).

\section{Beyond Capability Scores: Expanding the Scope of LLM Evaluation}\label{section:beyond}

The benchmarks reviewed in the previous sections show that LLM evaluation has gradually expanded from standard NLP tasks to knowledge, commonsense reasoning, mathematics, programming, expert-level questions, and more realistic problems. Newer benchmarks are generally more difficult and some of them are also designed to reduce contamination through private or dynamically updated test sets. However, making benchmarks more difficult does not completely solve the evaluation problem. A model that performs well on a benchmark does not necessarily have all the properties required for reliable deployment \citep{raji2021everything, hutchinson2022gaps}.

A benchmark score measures model performance under a particular set of conditions. Therefore, the conclusions that can be drawn from that score depend on the task, the evaluation protocol, the property being tested, and the setting in which the model will eventually be used \citep{wallach2024measurement}. As LLMs are increasingly used in interactive systems and agents, it becomes useful to separate three questions. First, can the model produce a correct answer on the benchmark? Second, does the model behave reliably when the conditions change or when the interaction becomes longer? Third, is the model or complete system suitable for the intended application? Table~\ref{tab:missing_dimensions} summarizes several dimensions related to these questions that are not covered well by the benchmarks and leader-boards reviewed above.

\subsection{Reliability Beyond Correctness}
Most conventional benchmarks evaluate whether the model produces the correct or preferred answer for a predefined input. This is useful for measuring capability, but a high score does not necessarily mean that the model is reliable under different conditions. For example, a model may obtain a high average accuracy while still being sensitive to changes in prompt wording \citep{sclar2024quantifying}, producing inconsistent answers across repeated runs, generating unsupported factual claims \citep{min2023factscore}, being poorly calibrated \citep{kadavath2022know}, or losing performance when the input distribution changes.

It is also important to note that benchmark scores can change for reasons other than an improvement in general model capability. As discussed in Sections~\ref{section:common_benchmarks} and \ref{section:standardiation}, contamination can increase measured performance, saturation can make a benchmark less useful for separating strong models \citep{ott2022mapping}, and different prompting, few-shot, scoring, or inference settings can change the final score. Therefore, reliability should not be judged only from aggregate accuracy. The evaluation should also determine whether the observed score is stable and whether it remains meaningful under reasonable variations of the evaluation conditions. In other words, there is a difference between showing that a model \textit{can} produce a correct answer under one benchmark configuration and showing that the benchmark score is \textit{reliable evidence} of model behavior more generally.

\subsection{Behavior Beyond Isolated Tasks}
Another limitation is that most benchmarks evaluate one prompt and one response at a time. This is appropriate for many standard tasks, but it becomes less representative when the model is used through a long interaction or as one component of a larger system.

Current applications may include multi-turn conversations, long contexts, retrieval, tools, memory, and sequential decisions. Agentic systems go further by allowing the model to create intermediate steps, call tools, inspect the results, revise its plan, and continue working toward a goal \citep{liu2024agentbench, mialon2024gaia}. In these cases, the behavior of the system is produced over several steps rather than by a single answer. Properties such as consistency across turns, correct use of context, tool selection, recovery from errors, propagation of earlier mistakes, and completion of long tasks are not measured by static question-answer benchmarks. Therefore, a model that performs well on an isolated reasoning or programming benchmark may still fail when the same abilities have to be coordinated across many steps. Depending on the application, the correct object of evaluation may be the base model itself or the complete system containing the model, prompts, retrieval components, tools, memory, and human interaction \citep{weidinger2023sociotechnical}.

\subsection{Suitability Beyond Capability}
The largest gap appears when benchmark capability is used to make deployment decisions. Capability benchmarks mainly answer the question ``can the model perform this task?''. A deployment decision requires an additional question: ``is this model or system appropriate for this use and under these conditions?''.

These questions are not equivalent. A model may score higher on knowledge or reasoning benchmarks but still be a worse choice for a particular application because of weaker factual reliability, safety behavior \citep{mazeika2024harmbench}, language and cultural coverage \citep{ahuja2023mega}, demographic performance differences \citep{parrish2022bbq}, computational cost, latency, or privacy constraints. On the other hand, a model with a lower average benchmark score may be more useful in practice because it is cheaper, can run locally, behaves more predictably, or performs better on the dimensions that matter for that application.

For this reason, safety, fairness, language coverage, privacy, efficiency, and human oversight should not simply be added to one universal leader-board and averaged into a single score. Their importance depends on the intended use. For example, selecting a model for multilingual education requires a different set of evidence from selecting a model for software development or for an autonomous tool-using agent. Combining all these dimensions into one number hides the trade-offs between models and can encourage conclusions that are not supported by the individual evaluations \citep{dehghani2021benchmark}.

\subsection{From Benchmark Performance to Evaluation Claims}
The evolution of LLM evaluation can therefore be understood as an expansion in the claims that benchmarks are expected to support, and not only as a progression toward larger or more difficult datasets.

\begin{figure}[]
    \centering
    \includegraphics[width=\textwidth]{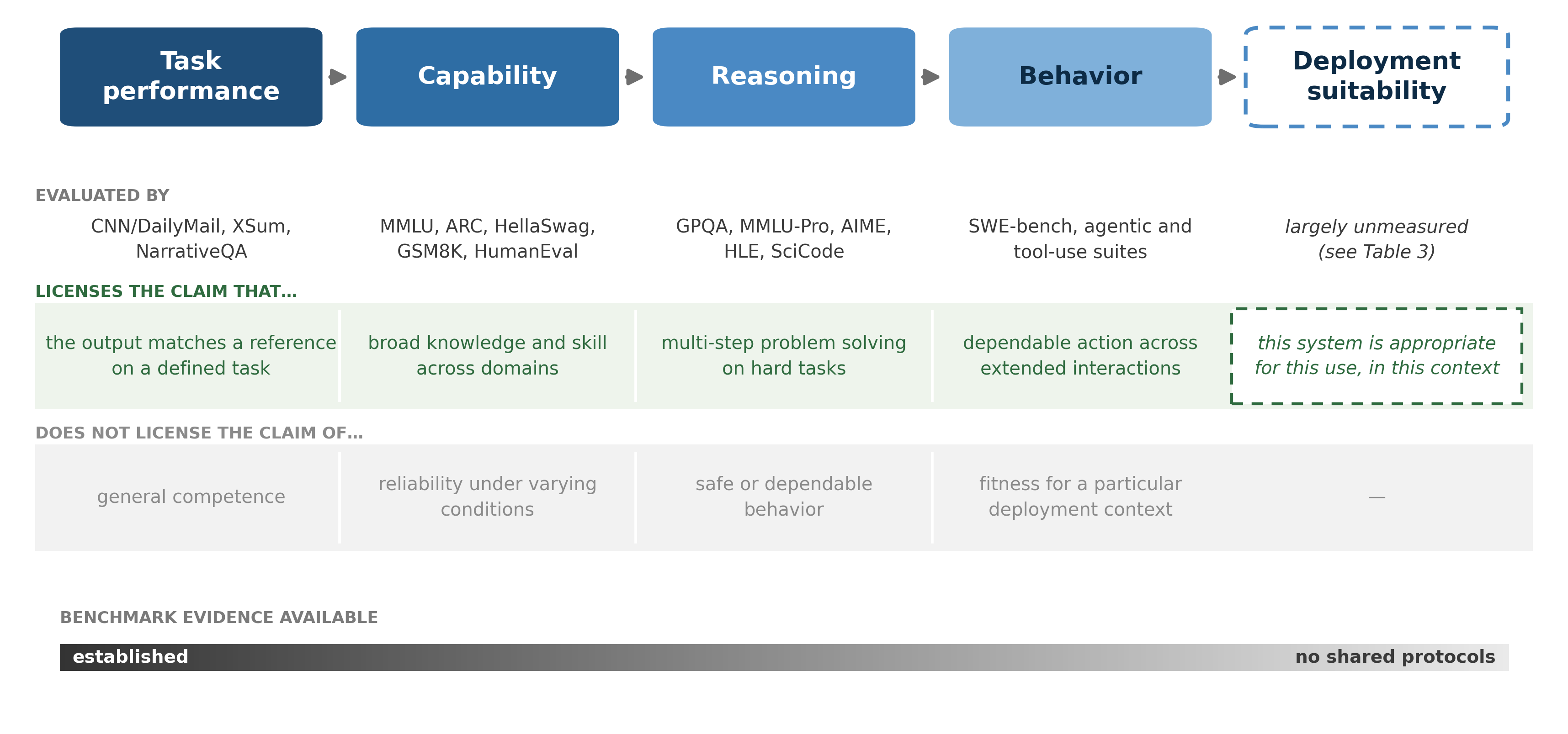}
    \caption{The expanding claims of LLM evaluation. Each stage licenses a stronger claim than the one
    before it, while the benchmark evidence supporting that claim becomes thinner. The terminal stage,
    deployment suitability, is the claim most often made in practice and the one for which no established
    benchmark tradition exists; the dimensions it would require are set out in
    Table~\ref{tab:missing_dimensions}.}
    \label{fig:claims}
\end{figure}

Figure~\ref{fig:claims} summarizes this progression and shows, for each stage, the type of claim that the evaluation supports, the stronger claim that it does not automatically support, and examples of the benchmark evidence currently available.

These stages should not be viewed as replacements for one another. Task-level benchmarks remain useful for measuring specific abilities, reasoning benchmarks test more difficult forms of performance, behavioral evaluations extend the analysis across several interactions or system components, and deployment-oriented evaluations ask whether the available evidence is sufficient for a decision in a specific context.

The distinction is important because a benchmark result only supports conclusions that are directly related to what the benchmark measured. A high knowledge score does not by itself show that the model is factually reliable. A high reasoning score does not show that the model behaves safely. Similarly, strong average capability does not show that the model is suitable for every population, application, or operating environment.

This leads to a broader view of evaluation. Benchmark design determines what is measured, the evaluation protocol determines how model behavior is produced and scored, and the interpretation of the results determines how those scores are used in research and deployment. Therefore, improving LLM evaluation requires more than adding new benchmarks or standardizing a single leader-board. It also requires attention to how benchmarks are selected, maintained, executed, interpreted, and used. The following section organizes these issues into three layers: governance and stewardship, evaluation protocol, and the interaction and consequences of evaluation results.

\section{LLM Evaluation as Infrastructure: A Three-Layer Framework}\label{section:framework}
Research on responsible AI and governance often studies fairness, transparency, and accountability at the model or deployment level \citep{cheong2024transparency, camilleri2024governance}, while benchmark surveys mainly organize tasks, datasets, and evaluation metrics \citep{an2025survey, zhang2024evaluation}. Other work argues that trustworthy AI should be studied as a sociotechnical problem \citep{toreini2020trustworthy, hagerty2019global}. These areas are closely related to benchmarking, because the benchmarks selected by the community influence which capabilities are emphasized and how progress is reported.

For this reason, we propose viewing LLM benchmarking as evaluation infrastructure. Benchmarks are not only static datasets used to produce scores. Together with leader-boards, evaluation software, reporting practices, and maintenance decisions, they create a common system through which model performance is compared. Similar to standards in other engineering fields, this system can support reproducibility and cumulative progress when its rules are clear, but it can also create inconsistent conclusions when the rules differ between platforms.

This interpretation is supported by several lines of previous work. Research on measurement validity shows that a benchmark score is only an operational measure of a broader property and should not automatically be treated as the property itself \citep{raji2021everything, wallach2024measurement, bean2025measuring}. Research on benchmark selection shows that rankings can change depending on which benchmarks are included and how the scores are combined \citep{dehghani2021benchmark, ott2022mapping}. Other work shows that metrics can lose value when they become direct optimization targets, which helps explain benchmark saturation and score chasing \citep{thomas2022metrics, bowman2021fix}. Sociotechnical evaluation expands the analysis from model capability to human interaction and system-level effects \citep{weidinger2023sociotechnical, liao2023gap}, while work on benchmark quality discusses how evaluations should be designed and maintained \citep{reuel2024betterbench, weidinger2025science}. Reporting and risk-management standards also assume that evaluation evidence will be documented in a structured way \citep{mitchell2019modelcards, nist2023airmf}. Based on these observations and on the problems identified in the previous sections, we divide LLM evaluation infrastructure into the following three layers.

\begin{itemize}

\item \textbf{Governance Layer: Ownership, Stewardship, and Norms:}
The governance layer concerns decisions about which benchmarks are adopted, who maintains them, when they are updated, and when they should be retired. These decisions are not only technical because they determine which measurements become standard in the field. At present, benchmark governance is distributed across academic laboratories, companies, and open-source communities, and these groups may have different objectives. Some prioritize transparency and reproducibility, while others prioritize fast comparison or public model ranking. Without clear maintenance rules, a benchmark may change in meaning over time or remain in use after it is saturated. Therefore, useful governance mechanisms can include benchmark versioning, clear ownership, update procedures, retirement policies, and common reporting practices. The observations in Sections~\ref{section:common_benchmarks} and \ref{section:standardiation} illustrate this problem. For example, Hugging Face retired both of its Open LLM leader-boards, CompassRank uses a proprietary benchmark suite, and benchmark validation practices differ substantially across datasets such as MuSR, IFEval, and MMLU-Pro. Benchmark quality criteria such as those proposed in \citep{reuel2024betterbench} can provide a starting point for more consistent stewardship.

\item \textbf{Protocol Layer: Methods, Reproducibility, and Technical Logic:}
The protocol layer concerns the exact way in which a model is evaluated. This includes the prompt, few-shot examples, system message, decoding parameters, temperature, repetition count, answer extraction, scoring metric, and statistical reporting. As shown by the leader-board comparison, these choices can change benchmark results even when the same model and benchmark are used. The problem becomes more important for reasoning models, where chain-of-thought prompting and test-time computation can strongly affect performance. Therefore, a benchmark score cannot be reproduced or interpreted correctly unless the evaluation protocol is clearly reported. Section~\ref{section:standardiation} shows this directly: common benchmarks receive different settings and metrics across leader-boards, and some reasoning evaluations use repetition counts that are not prescribed by the original benchmark authors. Dynamic benchmarks can help reduce contamination \citep{kiela2021dynabench}, but they do not by themselves standardize the way a model is queried and scored.

\item \textbf{Interaction and Consequence Layer: Incentives, Deployment, and Societal Meaning:}
The third layer concerns what happens after benchmark scores are published. Benchmarks do not only measure model progress; they can also influence it. Widely reported leader-board scores affect which capabilities receive research attention, which models are marketed as state of the art, and which systems are selected by users. When a benchmark becomes very influential, developers may optimize directly for that benchmark even if the score does not represent generalization, robustness, or safety. On the other hand, better evaluation choices can encourage progress on areas that are more relevant to practical use, such as multilingual performance, factuality, reliability, and long-horizon tasks. This becomes especially important as LLMs are used in healthcare, education, public services, and other high-impact applications. Human-preference leader-boards provide a simple example: once preference rankings became widely reported, they started to influence model development priorities in addition to measuring them \citep{chiang2024chatbotarena, zheng2023judging}.

\end{itemize}

\section{Principles for Future Evaluation Ecosystems}\label{section:principles}
Based on the observations in Sections~\ref{section:common_benchmarks} to \ref{section:framework}, several recommendations can be made for future LLM evaluation. These recommendations concern the complete evaluation ecosystem and not only the design of an individual benchmark.

\subsection{Report Multidimensional Evaluation Profiles Rather Than Scalar Rankings}
Since no single benchmark covers all LLM tasks and formats, and different evaluation strategies and metrics such as BERTScore, DiscoScore, ROUGE, and LLM-based evaluation measure different aspects of model performance \citep{zhang2020bertscore, zhao-etal-2023-discoscore, liu-etal-2023-g}, a standardized leader-board should evaluate models using a diverse set of benchmarks and metrics. The leader-board should also explain briefly what each benchmark and metric is intended to measure so that users can interpret the results according to their needs.

It is also important that the results are presented as a profile rather than only as one average score. Once dimensions such as safety, factuality, multilingual performance, efficiency, robustness, and calibration are included, averaging all results into one number hides important differences between models. For example, two models may have the same average score even though one is stronger in reasoning and the other is safer or more efficient. Therefore, a multidimensional profile provides more useful information for model selection and avoids treating model quality as a single context-independent quantity.

\subsection{Rigorously Evaluate Benchmarks}
Since benchmarks are being used as a measure of the capabilities of a model on a particular task it is the duty of benchmark authors and users to make sure that they produce reliable evaluations. As stated earlier, some authors are only relying on automated techniques that have not been verified to work reliably for the task. For example, MMLU-Pro uses Gemini 1.5 to validate that the distractor choices generated to augment the MCQ questions, but it is unclear if Gemini 1.5 is reliable for this task. Therefore, authors should evaluate their models using multiple techniques including human evaluations and automated checks or filters. The review of benchmarks above reports some of those automated techniques such as ensembles of linear classifiers \citep{sakaguchi} and LLMs like GPT-4 and Gemini 1.5 \citep{wang2024mmluprorobustchallengingmultitask}. The alignment of automated techniques with human evaluations gives assurance on the quality of evaluations and validates the adequacy of the automated techniques. Furthermore, leader-board providers and users should only report values on benchmarks that show extensive evaluations using proven techniques. 

\subsection{Match the Evaluation Configuration to the Intended Deployment Configuration}
Earlier evaluation recommendations often favored zero-shot settings because many users ask models questions without providing examples. However, current production systems frequently use system prompts, retrieval, few-shot examples, memory, and tools. Therefore, zero-shot evaluation is not automatically more representative than five-shot evaluation; each one represents a different configuration.

The evaluation configuration should instead be chosen to reflect the setting in which the model is expected to operate. The shot count, system message, decoding parameters, repetition count, answer extraction rule, and any retrieval or tool access should be reported clearly. If the intended deployment configuration is not known, it is preferable to report performance under several stated configurations. This shows how sensitive the model is to the evaluation setup and gives users more useful information than a single score obtained under an arbitrary setting.

\subsection{Evaluate All Models on Coding Benchmarks}
General purpose models may be evaluated on programming tasks by their developers \citep{jiang2024mixtral, openai2023gpt4}, and are marketed to be used on such tasks. Therefore, it is reasonable to evaluate all LLMs on coding benchmarks regardless of whether they are fine-tuned for coding tasks or not.

\subsection{Curate Larger Coding Benchmarks}
As demonstrated in figure \ref{fig:1}, coding benchmarks are small and unlikely to cover a lot of programming styles and use cases. Therefore, it is recommended to have larger coding benchmarks curated by relying on volunteer software engineers from top tech companies that adopt best practices. 

\subsection{Design Benchmarks for Temporal Robustness, Coverage, Process Visibility, and Real-World Grounding}
Several recommendations can be presented from this literature review for robust benchmark construction:

\textbf{Temporal Robustness}: Benchmarks should incorporate techniques to detect and/or prevent contamination. Good examples are LiveCodeBench's time-based approach or HLE's approach where the test set is kept private.

\textbf{Multi-Modal Assessment}: As LLMs become more capable, evaluations must consider multiple task types to provide a comprehensive capability assessment.

\textbf{Process Evaluation}: While final-answer accuracy remains important, benchmarks should also assess the validity of intermediate reasoning steps and the faithfulness of generated explanations. Earlier work on contrastive textual explanations demonstrated the importance of complementary evaluation criteria, including proximity, connectedness, and stability, for characterizing explanation quality \citep{el-zini-awad-2022-beyond}. This distinction becomes particularly relevant for reasoning-oriented LLMs, where apparently coherent chains of thought may misrepresent the factors underlying model predictions \citep{turpin2023language}. Future benchmarks should therefore distinguish among outcome correctness, intermediate-step validity, and explanation faithfulness.

\textbf{Real-World Grounding}: There is a shift towards real applications, like GitHub issues and scientific research problems. This change provides more meaningful capability assessment than previous artificial academic tasks.

\subsection{Acknowledge the Emerging Issue of Data Contamination}
Even if the aforementioned recommendations are implemented to develop more robust and standardized leader-boards for evaluating LLMs, it is imperative to acknowledge and shed light on the emerging threat of data contamination that can invalidate scores LLMs obtain on certain benchmarks. This in turn creates a false sense of progress, muddies model comparisons, and renders benchmarks useless \citep{li2023open}. 

\subsection{Ground Benchmark Selection in Stakeholder Needs}
Establishing a robust, future-proof, and standardized leader-board for large language models (LLMs) requires balancing benchmark diversity and standardization. A diverse benchmark suite ensures coverage of real-world use cases, while standardization is necessary for meaningful comparisons across models. We propose the following framework for constructing such a leader-board:

\begin{enumerate}
    \item \textbf{Stakeholder-Centric Benchmark Design:} We propose starting with conducting comprehensive surveys and structured interviews with a wide range of LLM users and stakeholders across several fields such as software development, law, healthcare, education, and creative writing. These interactions will help identify practical use cases of LLMs and common shortcomings.

    \item \textbf{Task and Category Identification:} After conducting surveys and interviews, the data should be analyzed quantitatively and qualitatively to identify tasks, themes and categories of interest. This inductive approach will guarantee that the benchmarks distribution is diverse and reflects real-world demands.

    \item \textbf{Benchmark Mapping and Gap Identification:} The identified categories will be used as a cornerstone of a survey of the existing literature to identify available benchmarks that evaluate LLMs in the categories discovered. For categories where no benchmarks currently exist, we propose encouraging the community to participate by either publishing a gap analysis paper or hosting challenges to incentivize dataset development.

    \item \textbf{Periodic Benchmark Refresh and Contamination Monitoring.} To battle benchmark contamination and ensure model progress, the benchmarks should be refreshed periodically. Questions should include timestamps that clearly separate them between versions. As with LiveCodeBench, \citep{livecodebenchLiveCodeBenchLeaderboard} this will allow researchers to distinguish between models trained on contaminated data and those generalizing to novel inputs.

\end{enumerate}

\section{Limitations and Research Agenda}\label{section:limitations}
This review has several limitations. First, the leader-board data in Section~\ref{section:standardiation} were collected up to April 2025 and represent the state of the platforms at that time. Leader-boards change frequently and some of the platforms discussed in this paper have since been modified or discontinued. The main observations of this review do not depend on the exact model scores, but readers interested in current rankings should consult the corresponding platforms directly. Second, the benchmark set in Table~\ref{tab:benchmark_info} is representative rather than exhaustive. Our selection criteria favor benchmarks that are widely used, well cited, or heavily downloaded, so good benchmarks with limited adoption may be under-represented. Third, this work reviews published papers, leader-board documentation, and public platform data, but does not independently re-run all of the evaluations.

These limitations also suggest several directions for future work. One useful experiment would be to evaluate the same set of models and benchmarks using the protocols of different leader-boards. This would quantify how much of the score variation comes from the evaluation protocol rather than from the model itself. Another direction is to track benchmark adoption, updates, and retirement over time in order to study benchmark governance empirically. More work is also needed to measure how benchmark popularity influences what model developers optimize and what models users choose to deploy. Finally, many of the dimensions listed in Table~\ref{tab:missing_dimensions} still lack the common and reproducible evaluation protocols that capability benchmarks have accumulated. Developing such protocols is necessary if multidimensional evaluation profiles are to become useful in practice.

\section{Conclusion}\label{section:conclusion}
In this review, we studied the evolution of LLM benchmarks, the main attempts at standardization through leader-boards, and the limitations of interpreting benchmark scores as complete measures of model quality. The benchmark analysis shows important differences in dataset size, construction method, and validation. Large summarization datasets are often created automatically, while many mathematics and programming benchmarks are smaller and require substantial human effort. The leader-board analysis also shows that platforms use different benchmark sets, few-shot settings, answer extraction methods, and evaluation metrics. Therefore, the ranking of a model depends partly on the leader-board and protocol used to evaluate it.

It is also important to note that many properties required in deployment are not measured well by standard capability benchmarks. These include factual reliability, safety, fairness, multilingual performance, calibration, long-horizon behavior, and system-level outcomes. A high benchmark score should therefore be interpreted as evidence about performance on the tested task and under the tested conditions, rather than as proof that the model is generally reliable or suitable for every application.

Based on these observations, we proposed viewing LLM benchmarking as evaluation infrastructure composed of three layers. The governance and stewardship layer determines which benchmarks are adopted, maintained, updated, and retired. The protocol layer determines how the model is prompted, evaluated, and scored. The interaction and consequence layer concerns how benchmark results affect research priorities, model selection, and deployment. This view helps connect technical evaluation choices to the broader way in which model progress is measured and communicated.

Future evaluation systems should therefore focus not only on producing more benchmarks, but also on maintaining existing ones, reporting evaluation settings clearly, checking for saturation and contamination, matching evaluation configurations to intended use cases, and presenting model performance as a multidimensional profile rather than one average score. As LLMs are used in a growing number of real-world and high-impact applications, reliable evaluation will depend on both the quality of individual benchmarks and the quality of the infrastructure that governs how these benchmarks are used.

\section*{Conflict of Interest Statement}
The authors declare that the research was conducted in the absence of any commercial or financial
relationships that could be construed as a potential conflict of interest.

\section*{Author Contributions}
HAK and MA conceived the study. HAK conducted the literature review, collected and analyzed the benchmark
and leaderboard data, produced the figures and tables, and drafted the manuscript. CA carried out part of
the literature review and updated it, drafted some of the figures, worked on the writing and organization,
contributed to the conceptual framework, and critically revised the manuscript. MA supervised the work,
contributed to the conceptual framework, and critically revised the manuscript. All authors approved the
submitted version and agree to be accountable for the content of the work.

\section*{Funding}
The authors would like to acknowledge the support of the University Research Board, the AI, Data Science and Computing Hub, the VIP and the Maroun Semaan Faculty of Engineering and Architecture at the American University of Beirut for funding this research and providing the essential infrastructure needed to conduct this study. 

\section*{Acknowledgments}
We acknowledge the use of AI assistants (ChatGPT, Claude, and Writefull) as language advisors only, to
assist with grammar, sentence structure, and transitions. No content, analysis, or conclusion in this
manuscript was generated by these tools.

\section*{Data Availability Statement}
All data analyzed in this review were obtained from publicly available sources. Benchmark metadata and
download counts were retrieved from the Hugging Face Hub, and model scores were obtained from the public
leaderboards cited in Section~\ref{section:standardiation}. No new data were generated.

\bibliographystyle{Frontiers-Harvard}
\bibliography{references}

\begingroup
\tiny
\setlength{\tabcolsep}{3pt}
\renewcommand{\arraystretch}{1.2}
\setlength{\LTleft}{0pt}
\setlength{\LTright}{0pt}
\begin{longtable}{|p{2.2cm}|p{1.35cm}|p{2.3cm}|p{1.75cm}|p{1.25cm}|p{0.8cm}|p{5.3cm}|}
\caption{The Citations, Monthly downloads, years of publication, and curation methods for various benchmarks}
\label{tab:benchmark_info}\\
\hline
\textbf{Category} &
\textbf{Format} &
\textbf{Benchmark} &
\textbf{Monthly Downloads (1000s)} &
\textbf{Citations (1000s)} &
\textbf{Year} &
\textbf{Curation Methods} \\
\hline
\endfirsthead

\multicolumn{7}{c}{\tablename\ \thetable\ -- continued from previous page}\\
\hline
\textbf{Category} &
\textbf{Format} &
\textbf{Benchmark} &
\textbf{Monthly Downloads (1000s)} &
\textbf{Citations (1000s)} &
\textbf{Year} &
\textbf{Curation Methods} \\
\hline
\endhead

\hline
\multicolumn{7}{r}{Continued on next page}\\
\endfoot

\hline
\endlastfoot

Commonsense and Reasoning & MCQ & ARC & 105.42 & .80 & 2018 & Unspecified. \\
  & MCQ & OpenBookQA & .20 & .65 & 2018 & Crowd-sourced \\
 & MCQ & HellaSwag & 6.32 & .77 & 2019 & Extracted from the ActivityNet video captions dataset, WikiHow, and Adversarial Generative Methods. \\
 & MCQ & WinoGrande & 248.86 & .73 & 2019 & Crowd-sourced collection and trained and evaluated ensemble of models to identify the most challenging questions. \\
 & MCQ & MMLU & 659.26 & .93 & 2020 & Manual curation by students using free online sources. \\
 & MCQ & BBH & 650.77 & .49 & 2022 & Filtered the original big bench dataset. \\
  & MCQ & MuSR & 234.76 & .006 & 2023 & Used an LLM to build reasoning trees and scenarios. \\
 & MCQ & GPQA & 257.36 & .059 & 2023 & Expert-written questions in scientific fields. \\
 & MCQ & MMLU-Pro & 152.26 & .016 & 2024 & Filtered MMLU, Used GPT-4 on STEAM website to generate questions, augmented other datasets. \\
 & Open Ended & Narrative QA & 1.74 & .60 & 2018 & Books from Project Gutenberg and movie scripts scraped from the internet. \\
 & Open Ended & IFEval & 3.136 & .071 & 2023 & Human-written prompts that are LLM augmented and evaluated. \\
 & Open Ended & Humanity's Last Exam & 9.27 & 0.04 & 2025 & Curated from Graduate level experts on 100 subjects from 500 institutions worldwide. \\
\hline
Knowledge & MCQ & TruthfulQA & 190.58 & .57 & 2021 & Written by authors on topics that humans may answer falsely due to wrong beliefs or misconceptions. \\
Knowledge & Open Ended & Natural Questions & 1.78 & 2.02 & 2019 & Anonymized Google search queries and answers that come from the first Wikipedia page. \\
\hline
Math & Open Ended & GSM8K & 269.55 & .94 & 2021 & Human-written to be solved in 2 to 8 steps. \\
 & Open Ended & Math & 11.89 & .42 & 2021 & Collection of High School Competition Problems. \\
 & Open Ended & Math 500 & 62.20 & - & 2024 & Reasoning steps generated by an LLM to solve Math problems and labeled by humans for correctness. \\
 & Open Ended & AIME (2024) & 14.38 & - & 2024 & Problems from the AIME Math competition. \\
 & Open Ended & AIME (2025) & 4.58 & - & 2025 & Problems from the AIME Math competition. \\
\hline
Summarization & Open Ended & CNN Dailymail & 120.44 & 3.81 & 2015 & Scraped from CNN and Dailymail websites. \\
 & Open Ended & XSum & 5.51 & 1.26 & 2018 & Collection of High School Competition Problems. \\
\hline
Programming & Open Ended & HumanEval & 293.85 & 1.93 & 2021 & Human-written. \\
 & Open Ended & MBPP & 137.10 & .63 & 2021 & Crowd-sourced questions and a small set of problems verified by authors. \\
 & Open Ended & MultiPL-E & 66.38 & .02 & 2022 & Translate HumanEval and MultiPL-E to other programming languages. \\
 & Open Ended & LiveCodeBench & 2.8 & .22 & 2024 & Problems from LeetCode, AtCoder, and CodeForces. \\
 & Open Ended & SciCode & - & 0.02 & 2024 & Research programming problems by scientists and AI researchers in many fields. \\
 & Open Ended & SWE-bench & 37.55 & .49 & 2024 & GitHub issues from 12 popular Python repositories with unit tests. \\
 & Open Ended & CodeForces & - & - & 2025 & Allow LLMs to participate in human coding competitions on the CodeForces Website. \\
\end{longtable}
\endgroup

\begingroup
\definecolor{tabyes}{rgb}{.306,.655,.18}
\definecolor{tabno}{rgb}{.914,.443,.196}
\definecolor{tabsub}{rgb}{.91,.91,.91}
\def\tY{\textcolor{tabyes}{\ding{51}}}%
\def\tN{\textcolor{tabno}{\ding{55}}}%
\def\tf{\fontsize{7}{8.5}\selectfont}%
\def\baselinestretch{1}\tf%
\setlength{\tabcolsep}{2pt}
\renewcommand{\arraystretch}{1.15}
\setlength{\LTleft}{0pt plus 1fill}
\setlength{\LTright}{0pt plus 1fill}
\setlength{\LTcapwidth}{\textwidth}
\begin{longtable}{|>{\tf\raggedright\arraybackslash}p{1.5cm}|>{\tf\raggedright\arraybackslash}p{3.6cm}|*{6}{>{\tf\centering\arraybackslash}p{1.55cm}|}}
\caption{Summary of the LLM leaderboards compared in this review. \ding{51}: included or evaluated; \ding{55}: not included or not evaluated; ?: not publicly disclosed.}
\label{tab:leaderboard}\\
\hline
\textbf{Category} & \textbf{Criterion} &
\textbf{Hugging\-face 1} & \textbf{Hugging\-face 2} &
\textbf{Stanford (Classic \& Lite)} & \textbf{BigCode} &
\textbf{Compass\-Rank} & \textbf{Artificial Analysis} \\
\hline
\endfirsthead

\multicolumn{8}{l}{\tf\tablename\ \thetable\ (continued from previous page)}\\
\hline
\textbf{Category} & \textbf{Criterion} &
\textbf{Hugging\-face 1} & \textbf{Hugging\-face 2} &
\textbf{Stanford (Classic \& Lite)} & \textbf{BigCode} &
\textbf{Compass\-Rank} & \textbf{Artificial Analysis} \\
\hline
\endhead

\hline
\multicolumn{8}{r}{\tf Continued on next page}\\
\endfoot

\hline
\endlastfoot

\textbf{General} & Year & 2023 & 2024 & 2021 & 2023 & 2023 & 2024 \\
 & Tests Open-Source Models   & \tY & \tY & \tY & \tY & \tY & \tY \\
 & Tests Closed-Source Models & \tN & \tN & \tY & \tN & \tY & \tY \\
\hline
\textbf{Benchmarks}
 & AIME (2024)          & \tN & \tN & \tN & \tN & ? & \tY \\
 & ARC                  & \tY & \tN & \tN & \tN & ? & \tN \\
 & BBH                  & \tN & \tY & \tN & \tN & ? & \tN \\
 & CNN Dailymail        & \tN & \tN & \tY & \tN & ? & \tN \\
 & GPQA                 & \tN & \tY & \tN & \tN & ? & \tN \\
 & GPQA Diamond         & \tN & \tN & \tN & \tN & ? & \tY \\
 & GSM8K                & \tY & \tN & \tY & \tN & ? & \tN \\
 & HellaSwag            & \tY & \tN & \tY & \tN & ? & \tN \\
 & HumanEval            & \tN & \tN & \tN & \tY & ? & \tY \\
 & Humanity's Last Exam & \tN & \tN & \tN & \tN & ? & \tY \\
 & IFEval               & \tN & \tY & \tN & \tN & ? & \tN \\
 & LiveCodeBench        & \tN & \tN & \tN & \tN & ? & \tY \\
 & Math                 & \tN & \tY & \tY & \tN & ? & \tN \\
 & Math 500             & \tN & \tN & \tN & \tN & ? & \tY \\
 & MBPP                 & \tN & \tN & \tN & \tN & ? & \tN \\
 & MMLU                 & \tY & \tN & \tY & \tN & ? & \tN \\
 & MMLU-Pro             & \tN & \tY & \tN & \tN & ? & \tY \\
 & MultiPL-E            & \tN & \tN & \tN & \tY & ? & \tN \\
 & MuSR                 & \tN & \tY & \tN & \tN & ? & \tN \\
 & Narrative QA         & \tN & \tN & \tY & \tN & ? & \tN \\
 & Natural Questions    & \tN & \tN & \tY & \tN & ? & \tN \\
 & OpenBookQA           & \tN & \tN & \tY & \tN & ? & \tN \\
 & SciCode              & \tN & \tN & \tN & \tN & ? & \tY \\
 & TruthfulQA           & \tY & \tN & \tY & \tN & ? & \tN \\
 & WinoGrande           & \tY & \tN & \tN & \tN & ? & \tN \\
 & XSum                 & \tN & \tN & \tY & \tN & ? & \tN \\
\hline
\multirow{2}{=}{\tf\textbf{Models Evaluated}}
 & \multicolumn{7}{c|}{\cellcolor{tabsub}\tf\textbf{General Models}} \\
 & Aya-23-8B                  & \tY & \tY & \tN & \tN & \tN & \tN \\
 & Aya-23-35B                 & \tN & \tY & \tN & \tN & \tN & \tN \\
 & C4ai-command-r-v01         & \tY & \tY & \tN & \tN & \tN & \tN \\
 & C4ai-command-r-plus        & \tY & \tY & \tN & \tN & \tN & \tN \\
 & Claude 3 Haiku             & \tN & \tN & \tY & \tN & \tN & \tN \\
 & Claude 3 Sonnet            & \tN & \tN & \tY & \tN & \tN & \tN \\
 & Claude 3 Opus              & \tN & \tN & \tY & \tN & \tY & \tN \\
 & Claude 3.5 Sonnet          & \tN & \tN & \tY & \tN & \tY & \tN \\
 & DeepSeek V3 (Mar '25)      & \tN & \tN & \tN & \tN & \tN & \tY \\
 & Falcon-7b                  & \tY & \tY & \tY & \tN & \tN & \tN \\
 & Falcon-7b-instruct         & \tY & \tY & \tY & \tN & \tN & \tN \\
 & Falcon-40b                 & \tY & \tY & \tY & \tN & \tN & \tN \\
 & Falcon-180B                & \tY & \tN & \tN & \tN & \tN & \tN \\
 & Gemini 2.0 Flash           & \tN & \tN & \tN & \tN & \tN & \tY \\
 & Gemma 3 27B                & \tN & \tN & \tN & \tN & \tN & \tY \\
 & GPT-3.5-turbo              & \tN & \tN & \tY & \tN & \tY & \tN \\
 & GPT-4                      & \tN & \tN & \tY & \tN & \tY & \tY \\
 & GPT-4o                     & \tN & \tN & \tY & \tN & \tY & \tN \\
 & GPT-4o (Nov '24)           & \tN & \tN & \tN & \tN & \tN & \tY \\
 & GPT-4o-mini                & \tN & \tN & \tY & \tN & \tY & \tN \\
 & GPT-4.1                    & \tN & \tN & \tN & \tN & \tN & \tY \\
 & GPT-4.1 mini               & \tN & \tN & \tN & \tN & \tN & \tY \\
 & Grok 3                     & \tN & \tN & \tN & \tN & \tN & \tY \\
 & Llama-2-7b-hf              & \tY & \tY & \tY & \tN & \tY & \tN \\
 & Llama-2-7b-chat-hf         & \tY & \tY & \tN & \tN & \tN & \tN \\
 & Llama-2-13b-hf             & \tY & \tY & \tY & \tN & \tN & \tN \\
 & Llama-2-13b-chat-hf        & \tY & \tY & \tN & \tN & \tY & \tN \\
 & Llama-2-70b-hf             & \tY & \tY & \tY & \tN & \tY & \tN \\
 & Llama-2-70b-chat-hf        & \tY & \tY & \tN & \tN & \tY & \tN \\
 & Llama-3-8B                 & \tY & \tY & \tN & \tN & \tY & \tN \\
 & Llama-3-8B-Instruct        & \tY & \tY & \tY & \tN & \tN & \tN \\
 & Llama-3-70B                & \tY & \tY & \tN & \tN & \tY & \tN \\
 & Llama-3-70B-Instruct       & \tY & \tY & \tY & \tN & \tY & \tN \\
 & Llama-3.1-8B               & \tN & \tY & \tN & \tN & \tN & \tN \\
 & Llama-3.1-8B-Instruct      & \tN & \tY & \tN & \tN & \tN & \tN \\
 & Llama-3.1-70B              & \tN & \tY & \tN & \tN & \tN & \tN \\
 & Llama-3.1-70B-Instruct     & \tN & \tY & \tY & \tN & \tN & \tN \\
 & Llama 4 Scout              & \tN & \tN & \tN & \tN & \tN & \tY \\
 & Llama 4 Maverick           & \tN & \tN & \tN & \tN & \tN & \tY \\
 & Mistral-7B-v0.1            & \tY & \tY & \tY & \tN & \tY & \tN \\
 & Mistral-7B-Instruct-v0.2   & \tY & \tY & \tN & \tN & \tN & \tN \\
 & Mistral Large 2 (Nov '24)  & \tN & \tN & \tN & \tN & \tN & \tY \\
 & Mixtral-8x7B-Instruct-v0.1 & \tY & \tY & \tN & \tN & \tY & \tN \\
 & Nova Pro                   & \tN & \tN & \tN & \tN & \tN & \tY \\
 & Phi-3-mini-4k-instruct     & \tY & \tY & \tN & \tN & \tN & \tN \\
 & Phi-3-mini-128k-instruct   & \tY & \tY & \tN & \tN & \tY & \tN \\
 & Phi-3-small-8k-instruct    & \tN & \tY & \tY & \tN & \tN & \tN \\
 & Phi-3-small-128k-instruct  & \tN & \tY & \tN & \tN & \tN & \tN \\
 & Phi-3-medium-4k-instruct   & \tY & \tY & \tY & \tN & \tN & \tN \\
 & Phi-3-medium-128k-instruct & \tY & \tY & \tN & \tN & \tN & \tN \\
 & Qwen2-0.5B                 & \tY & \tY & \tN & \tN & \tN & \tN \\
 & Qwen2-0.5B-Instruct        & \tN & \tY & \tN & \tN & \tN & \tN \\
 & Qwen2-1.5B                 & \tY & \tY & \tN & \tN & \tN & \tN \\
 & Qwen2-1.5B-Instruct        & \tN & \tY & \tN & \tN & \tN & \tN \\
 & Qwen2-7B                   & \tY & \tY & \tN & \tN & \tN & \tN \\
 & Qwen2-7B-Instruct          & \tN & \tY & \tN & \tN & \tN & \tN \\
 & Qwen2-72B                  & \tY & \tY & \tN & \tN & \tN & \tN \\
 & Qwen2-72B-Instruct         & \tN & \tY & \tY & \tY & \tY & \tN \\
 & Qwen2.5-0.5B               & \tN & \tY & \tN & \tN & \tN & \tN \\
 & Qwen2.5-0.5B-Instruct      & \tN & \tY & \tN & \tN & \tN & \tN \\
 & Qwen2.5-1.5B               & \tN & \tY & \tN & \tN & \tN & \tN \\
 & Qwen2.5-1.5B-Instruct      & \tN & \tY & \tN & \tN & \tN & \tN \\
 & Qwen2.5-3B                 & \tN & \tY & \tN & \tN & \tN & \tN \\
 & Qwen2.5-3B-Instruct        & \tN & \tY & \tN & \tN & \tN & \tN \\
 & Qwen2.5-7B                 & \tN & \tY & \tN & \tN & \tN & \tN \\
 & Qwen2.5-7B-Instruct        & \tN & \tY & \tN & \tN & \tN & \tN \\
 & Qwen2.5-14B                & \tN & \tY & \tN & \tN & \tN & \tN \\
 & Qwen2.5-14B-Instruct       & \tN & \tY & \tN & \tN & \tN & \tN \\
 & Qwen2.5-32B                & \tN & \tY & \tN & \tN & \tN & \tN \\
 & Qwen2.5-32B-Instruct       & \tN & \tY & \tN & \tN & \tN & \tN \\
 & Qwen2.5-72B                & \tN & \tY & \tN & \tN & \tN & \tN \\
 & Qwen2.5-72B-Instruct       & \tN & \tY & \tN & \tN & \tN & \tN \\
 & Yi-6B                      & \tY & \tY & \tN & \tN & \tY & \tN \\
 & Yi-9B                      & \tY & \tY & \tN & \tN & \tN & \tN \\
 & Yi-34B                     & \tY & \tY & \tN & \tN & \tY & \tN \\
 & Yi-34B-Chat                & \tY & \tY & \tN & \tN & \tN & \tN \\
 & Zephyr-7b-beta             & \tY & \tY & \tN & \tN & \tN & \tN \\
 & Zephyr-7b-gemma-v0.1       & \tY & \tY & \tN & \tN & \tN & \tN \\
\cline{2-8}
 & \multicolumn{7}{c|}{\cellcolor{tabsub}\tf\textbf{Coding Models}} \\
 & CodeLlama-7b                  & \tN & \tN & \tN & \tY & \tN & \tN \\
 & CodeLlama-7b-Instruct         & \tN & \tN & \tN & \tY & \tN & \tN \\
 & CodeLlama-7b-Python           & \tN & \tN & \tN & \tY & \tN & \tN \\
 & CodeLlama-13b                 & \tN & \tN & \tN & \tY & \tN & \tN \\
 & CodeLlama-13b-Instruct        & \tN & \tN & \tN & \tY & \tN & \tN \\
 & CodeLlama-13b-Python          & \tN & \tN & \tN & \tY & \tN & \tN \\
 & CodeLlama-34b                 & \tN & \tN & \tN & \tY & \tN & \tN \\
 & CodeLlama-34b-Instruct        & \tN & \tN & \tN & \tY & \tN & \tN \\
 & CodeLlama-34b-Python          & \tN & \tN & \tN & \tY & \tN & \tN \\
 & CodeLlama-70b                 & \tN & \tN & \tN & \tY & \tN & \tN \\
 & CodeLlama-70b-Instruct        & \tN & \tN & \tN & \tY & \tN & \tN \\
 & CodeLlama-70b-Python          & \tN & \tN & \tN & \tY & \tN & \tN \\
 & OctoCoder-15B                 & \tN & \tN & \tN & \tY & \tN & \tN \\
 & OctoGeeX-7B                   & \tN & \tN & \tN & \tY & \tN & \tN \\
 & Phind-CodeLlama-34B-Python-v1 & \tN & \tN & \tN & \tY & \tN & \tN \\
 & StarCoder-15B                 & \tN & \tN & \tN & \tY & \tN & \tN \\
 & StarCoder2-7B                 & \tN & \tN & \tN & \tY & \tN & \tN \\
 & StarCoder2-15B                & \tN & \tN & \tN & \tY & \tN & \tN \\
 & WizardCoder-3B-V1.0           & \tN & \tN & \tN & \tY & \tN & \tN \\
 & WizardCoder-15B-V1.0          & \tN & \tN & \tN & \tY & \tN & \tN \\
 & WizardCoder-Python-13B-V1.0   & \tN & \tN & \tN & \tY & \tN & \tN \\
 & WizardCoder-Python-34B-V1.0   & \tN & \tN & \tN & \tY & \tN & \tN \\
\cline{2-8}
 & \multicolumn{7}{c|}{\cellcolor{tabsub}\tf\textbf{Reasoning Models}} \\
 & Claude 3.7 Sonnet Thinking              & \tN & \tN & \tN & \tN & \tN & \tY \\
 & DeepSeek R1                             & \tN & \tN & \tN & \tN & \tN & \tY \\
 & Gemini 2.5 Pro Preview                  & \tN & \tN & \tN & \tN & \tN & \tY \\
 & Grok 3 mini Reasoning (high)            & \tN & \tN & \tN & \tN & \tN & \tY \\
 & Llama 3.1 Nemotron Ultra 253B Reasoning & \tN & \tN & \tN & \tN & \tN & \tY \\
 & o3-mini (high)                          & \tN & \tN & \tN & \tN & \tN & \tY \\
 & o4-mini (high)                          & \tN & \tN & \tN & \tN & \tN & \tY \\
\hline
\textbf{Metrics}
 & Accuracy            & \tY & \tY & \tN & \tN & ? & ? \\
 & Exact Match         & \tN & \tY & \tY & \tN & ? & ? \\
 & F1 Score            & \tN & \tN & \tY & \tN & ? & ? \\
 & Log Likelihood      & \tY & \tY & \tN & \tN & ? & ? \\
 & MC2                 & \tY & \tN & \tN & \tN & ? & ? \\
 & Normalized Accuracy & \tY & \tY & \tN & \tN & ? & ? \\
 & pass@1              & \tN & \tN & \tN & \tY & ? & ? \\
 & ROUGE-2             & \tN & \tN & \tY & \tN & ? & ? \\
\end{longtable}
\endgroup

\begin{table}[!ht]
\small
\centering
\caption{Evaluation dimensions that fall outside the capability benchmarks and leaderboards reviewed in
Sections~\ref{section:common_benchmarks} and \ref{section:standardiation}.}
\label{tab:missing_dimensions}
\begin{tabularx}{\textwidth}{|l|X|X|}
\hline
\textbf{Dimension} & \textbf{Question it answers} & \textbf{Why capability scores under-determine it} \\
\hline
Safety and harmfulness & Does the system refuse or comply with harmful requests, and does it over-refuse
benign ones? & Accuracy on a knowledge or reasoning task carries no information about refusal behavior
under adversarial prompting \citep{mazeika2024harmbench}. \\
\hline
Factuality and grounding & Are generated claims supported by evidence, and are they attributable to a
source? & Multiple-choice correctness does not test whether free-form generation is factually supported
\citep{min2023factscore}. \\
\hline
Bias and fairness & Does performance differ across demographic groups or social contexts? & Aggregate
scores average over subgroups and can hide disparities entirely \citep{parrish2022bbq}. \\
\hline
Multilingual and cultural coverage & Does performance hold outside high-resource English settings? &
Predominantly English benchmarks provide no evidence for the languages in which many deployments operate
\citep{ahuja2023mega}. \\
\hline
Uncertainty and calibration & Does expressed confidence track actual correctness? & A score records whether
an answer was right, not whether the model knew it was right \citep{kadavath2022know}. \\
\hline
Human preference and LLM-as-judge & Do outputs satisfy users, and is the judge itself reliable? & Judge
models inherit their own biases, and preference rankings measure a different construct from task accuracy
\citep{zheng2023judging, chiang2024chatbotarena}. \\
\hline
Agentic and tool-use behavior & Does the system act reliably over multi-step, tool-mediated tasks? &
Single-turn scoring cannot observe error propagation, recovery, or long-horizon completion
\citep{liu2024agentbench, mialon2024gaia}. \\
\hline
Deployment-level and human--AI outcomes & Does the deployed system improve outcomes for the people using
it? & Model-level evaluation does not measure the performance of the system in which the model is embedded
\citep{weidinger2023sociotechnical, liao2023gap}. \\
\hline
\end{tabularx}
\end{table}

\section*{Figure captions}

\end{document}